\documentclass[final,5p,times,twocolumn,numbers]{elsarticle}

\usepackage{amssymb}
\usepackage{tikz}
\usepackage{pgfplots}
\pgfplotsset{compat=newest}
\usepackage{float}
\usepackage[colorlinks=true,
            linkcolor=blue,
            citecolor=blue,
            urlcolor=blue]{hyperref}
\usepackage{caption}
\usepackage{booktabs}
\usepackage{tabularx}
\usepackage{rotating}
\usepackage{url}

\usepackage{algorithm}
\usepackage{algpseudocode}
\usepackage{amsmath,amssymb}
\usepackage{comment}
\newcommand{\N}{\mathbb{N}}
\newcommand{\Nzero}{\mathbb{N}_0}

\journal{Neurocomputing}

\begin{document}

\begin{frontmatter}

\title{FLASCHE: A Feedforward Location Activated Spike-based Computational-CAM Hardening Edge-processor Using Hierarchical Feature Extraction for Rapid On-Chip Learning and Inference}

\author[first]{Dongwhi Kim}

\author[first]{Hyunki Rhim}

\author[first]{Huiseong Choi}

\author[first]{Sumin Kim}

\author[first]{Joohwan Park}

\author[second]{Choong Seon Hong\corref{cor1}}

\author[first]{Sang Hoon Hong\corref{cor2}}

\cortext[cor1]{Corresponding author.}
\cortext[cor2]{Corresponding author.}

\affiliation[first]{organization={Dept. Electronic Engineering, Kyung Hee University},
            addressline={},
            city={Yongin},
            postcode={10174},
            state={},
            country={South Korea}}

\affiliation[second]{organization={Dept. Artificial Intelligence, Kyung Hee University},
            addressline={},
            city={Yongin},
            postcode={10174},
            state={},
            country={South Korea}}

\begin{abstract}
In this paper, we introduce a memory centric learning algorithm suitable for edge devices. In particular, an advanced spike location dependent plasticity(SLDP) algorithm suitable for hardware implementation, FLASCHE,  is developed to utilize Content-Addressable Memory(CAM) in a scalable fashion. The algorithm avoids the use of multiplication. Instead, it relies on hardware-friendly pattern matching, counting, summation, and sorting. The algorithm is developed on MNIST dataset, where inputs are 8 bit values. We employ a hybrid input processing data structure where 8 bits of input are used to form convolution filters, while the learning mechanism is based on a subarray of 1 bit spike representations for a pixel location. This hybrid structure enables a compact CAM structure and allows scaling to larger images. On an MNIST dataset, we achieved 97.97$\%$ accuracy for software simulation, which could also be achieved in hardware without loss of accuracy. As a proof of concept, we programmed a scaled down learning/inferencing model for a Digits dataset based on our architecture on an FPGA to demonstrate 99.33$\%$ accuracy with core learning and inference computation times of 6.9 ms for a 1500 training image dataset and 7.5 $\mu$s/image  respectively, at a 50 MHz clock rate. Our architecture demonstrates that the algorithm can be applied to fields where low-power, rapid on-device learning is required.   

\end{abstract}

\begin{keyword}

Spiking neural networks(SNN) \sep Processing-in-memory (PIM) \sep Field-programmable gate array (FPGA) \sep Neuromorphic hardware accelerator \sep On-chip learning \sep Edge computing

\end{keyword}

\end{frontmatter}

\section{Introduction}

Spiking Neural Networks (SNNs) have emerged as biologically-inspired computational models that mimic the neural signaling mechanisms of the human brain. As highlighted in a recent study \cite{Zhang}, while traditional Artificial Neural Networks (ANNs) face critical energy bottlenecks at the edge due to computationally expensive continuous real-number operations, SNNs provide a highly efficient alternative. Due to their event-driven and asynchronous information processing characteristics, SNNs offer significantly higher energy efficiency and lower communication costs compared to conventional ANNs, positioning them as promising candidates for low-power intelligence in edge devices.

The fundamental constraint of SNNs stems from the discrete and non-differentiable nature of spike events, which inherently prevents the direct calculation of gradients required for standard backpropagation. To address this limitation, recent supervised learning frameworks, such as spatio-temporal backpropagation (STBP) \cite{Wu_2018}, have introduced surrogate gradient methods that utilize differentiable approximation functions to enable high-performance end-to-end training. However, according to \cite{Neftci}, while surrogate gradient methods successfully approximate discontinuous spike signals to enable supervised learning, they inevitably reintroduce high-precision multiply-accumulate (MAC) operations. This directly contradicts the original motivation for using SNNs: low-power and efficient processing. Furthermore, as highlighted by \cite{Roy}, applying such conventional high-precision operations forces SNN hardware to face severe memory bottlenecks. The fundamental cause of this inefficiency is rooted in the data movement bottleneck; \cite{Horowitz} demonstrated that the energy cost of fetching data from memory overwhelmingly dominates the overall computing power compared to the mathematical operations themselves. Consequently, computational and hardware costs tend to regress toward traditional ANN levels. In resource-constrained edge environments, data movement costs and high-precision numerical operations are major contributors to power consumption and latency.

\begin{figure}[h]
    \centering
    \includegraphics[width=\linewidth]{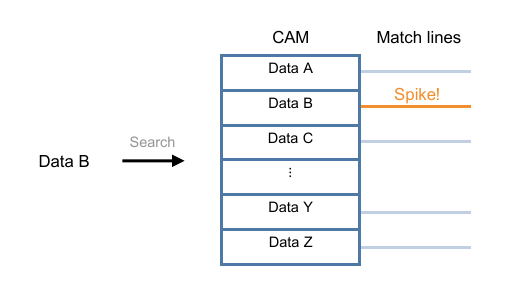}
    \caption{Conceptual overview of CAM}
    \label{fig:cam_concept}
\end{figure}

To overcome these limitations, memory-centric approaches have emerged as a viable alternative. According to recent comprehensive reviews on in-memory computing (IMC) \cite{Mannocci}, performing computations directly where the data reside, effectively resolves the von Neumann bottleneck and the overhead incurred by complex MAC operations. Inspired by this IMC paradigm, architectures that drastically reduce processing costs by substituting complex arithmetic with simple, high-speed comparison and search operations have gained significant attention. Building upon this concept, Processing-in-memory (PIM) architectures—specifically Content-Addressable Memory (CAM) (\textbf{Fig.~\ref{fig:cam_concept}}) utilizing SLDP—have been recently introduced \cite{Kim_2023_SLDP}.

As comprehensively described by  \cite{Pagiamtzis}, unlike conventional Random Access Memory(RAM) that retrieves data based on specific memory addresses, CAM functions as a high-speed search hardware. It compares the input search word against the entire stored data in parallel and activates the match lines of all entries that satisfy the query within a single clock cycle. By utilizing this PIM structure based on CAM's massive parallel matching capability as a core operation, this study proposes a new on-chip learning algorithm, Feedforward Location Activated Spike-based Computational-CAM Hardening Edge-processor(FLASCHE). This algorithm effectively circumvents the non-differentiability of spikes while entirely bypassing complex multiplications and floating-point operations. The main contributions of this paper are as follows:

\subsection*{Main Contributions}

\begin{enumerate}
    \item \textbf{CAM-based MAC/FP-free on-chip learning framework (FLASCHE):} We propose FLASCHE, a CAM-based digital PIM learning/inference pipeline that is scalable to multilayer models. The algorithm bypasses spike non-differentiability without backpropagation, structurally eliminating the need for multiplications and floating-point operations.
    \item \textbf{CAM native feature extraction and learning mechanisms:} We introduce (i) a CAM-assisted top-filter selection mechanism that counts frequency of local binary patterns per class via parallel CAM matching and uses the top-k patterns as convolution filters, and (ii) a count-based scoring rule based on match counting and rank-based lookup inference.
    \item \textbf{Scalable FPGA-friendly CAM emulation architecture:} We design an entry-distributed Block RAM(BRAM)-based CAM/CCAM(Computational CAM) mapping that realizes large-scale parallel matching efficiently and scales with BRAM bandwidth by packing multiple entries per BRAM word.
    \item \textbf{End-to-end SW/HW implementation and benchmarking:} We provide functionally equivalent SW/HW implementations and report real-time throughput/accuracy, establishing a reproducible baseline for CAM-based on-chip learning.
\end{enumerate}

\section{Background and Motivation}

\subsection{Background}
Although surrogate gradient-based learning methods \cite{Neftci} have addressed the non-differentiability of spikes \cite{Lee}, \cite{Wu_2018}, they inevitably rely on high-precision floating-point arithmetic and extensive multiply–accumulate (MAC) operations, fundamentally undermining the hardware efficiency of SNNs \cite{Roy}, \cite{Horowitz}. To overcome this, SLDP \cite{Kim_2023_SLDP} introduced a feedforward MAC-free learning paradigm utilizing a CAM-based digital processing-in-memory (DPIM) architecture. The SLDP operates on a location-based mechanism, where the significance of patterns for all locations of the image for a class is determined by accumulating their individual occurrence frequency at their respective spatial coordinates.

Despite its hardware friendliness, the SLDP suffers from structural limitations compared to \textbf{Convolutional Neural Networks (CNNs)}. Unlike CNNs, which employ deep stacks of \textbf{convolutional layers} to hierarchically abstract features ranging from simple edges to complex objects, the SLDP architecture relies on a shallow structure consisting of single-stage filtering and immediate pattern matching. This absence of multi-stage feature abstraction prevents the model from effectively capturing complex semantic features, thereby limiting its performance on complex datasets.

Moreover, SLDP treats all extracted patterns uniformly, ignoring the skewed distribution of informative patterns in real-world data, which constrains its expressive power. Furthermore, from a hardware implementation perspective, directly instantiating large-scale CAMs on FPGAs is practically infeasible due to resource constraints \cite{Lin}, \cite{Guo}. Consequently, a method to efficiently reduce CAM operations is required.

\subsection{Motivation}

Traditional deep learning training is based on backpropagation and gradient descent, utilizing high-precision numerical computations and iterative MAC operations as its core mechanisms. Although effective in achieving high accuracy, this approach introduces structural bottlenecks for on-chip learning, including prohibitive computational complexity, high power consumption, memory bandwidth overhead, and substantial hardware area requirements. Especially in edge environments, where real-time learning and inference must coexist within constrained resources, practical implementation using only differentiation-based frameworks remains a significant challenge \cite{Lin}.
SNNs offer benefits such as event-driven processing and sparse activations \cite{Zhang}; however, the non-differentiable nature of spikes complicates the direct application of standard backpropagation \cite{Lee}. Although surrogate-gradient methods mitigate this \cite{Wu_2018}, they often reintroduce the need for large-scale MAC and high-precision accumulation \cite{Neftci}, thus failing to fully exploit the inherent advantages of SNNs—low power and low latency \cite{Roy}. Meanwhile, despite the successes in computational optimization, FPGA/ASIC accelerator research continues to rely on complex data paths and memory hierarchies, struggling to balance learnability with hardware simplicity \cite{Frenkel}.
To address these gaps in existing research, this work presents a MAC-free learning paradigm that integrates the learning rule with CAM-based associative retrieval \cite{Mannocci}, centered on SLDP \cite{Kim_2023_SLDP}. Rather than employing gradient-based weight updates, we utilize the statistics of spatial pattern occurrences as learning signals. These are directly mapped onto a CAM/Counter architecture, unifying learning and inference into a streamlined hardware procedure \cite{Pagiamtzis}.

Although the original SLDP has strengths in hardware friendliness, it suffers from several limitations: (1) limited representational power due to single-stage filtering, (2) the lack of an informative pattern selection mechanism, and (3) physical constraints in mapping large-scale CAMs, as well as a lack of prototype hardware. To overcome these, FLASCHE incorporates hierarchical feature extraction (e.g., edge-to-curve), dynamic top-filter selection, and BRAM-based distributed CAM emulation. Consequently, FLASCHE preserves the biological inspiration of spike-timing-dependent plasticity (STDP) while extending it into a practical on-chip learning framework via a CAM-based architecture that can be implemented on an FPGA.

\subsubsection{SLDP: Inspired by STDP}

\begin{figure*}[t]
    \centering
    \includegraphics[width=\textwidth]{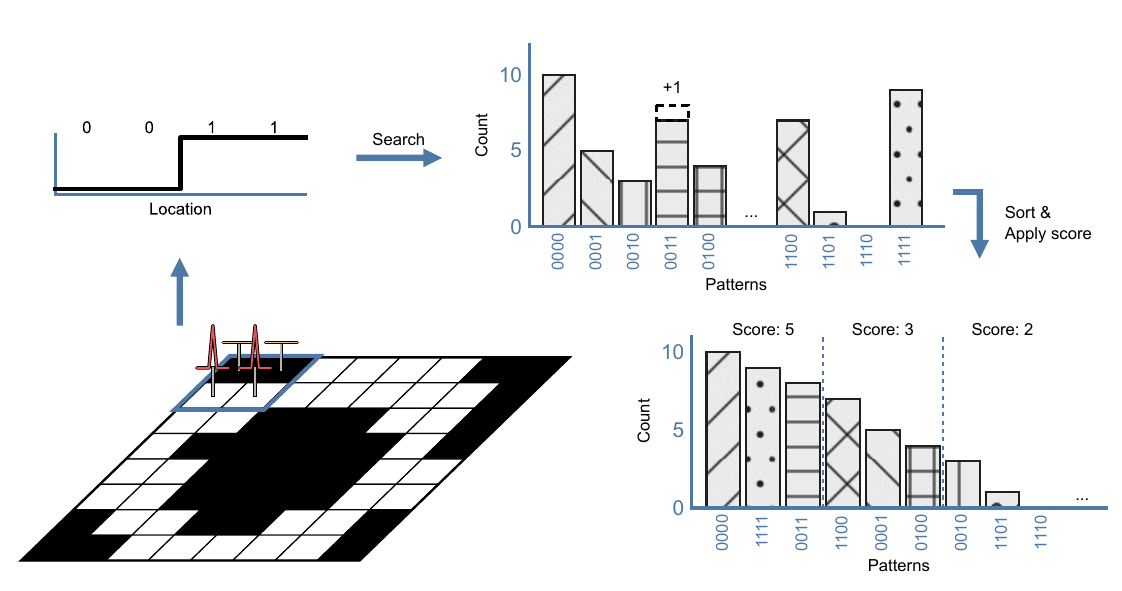}
    \caption{SLDP}
    \label{fig:sldp}
\end{figure*}

\begin{figure}[h]
    \centering
    \includegraphics[width=\linewidth]{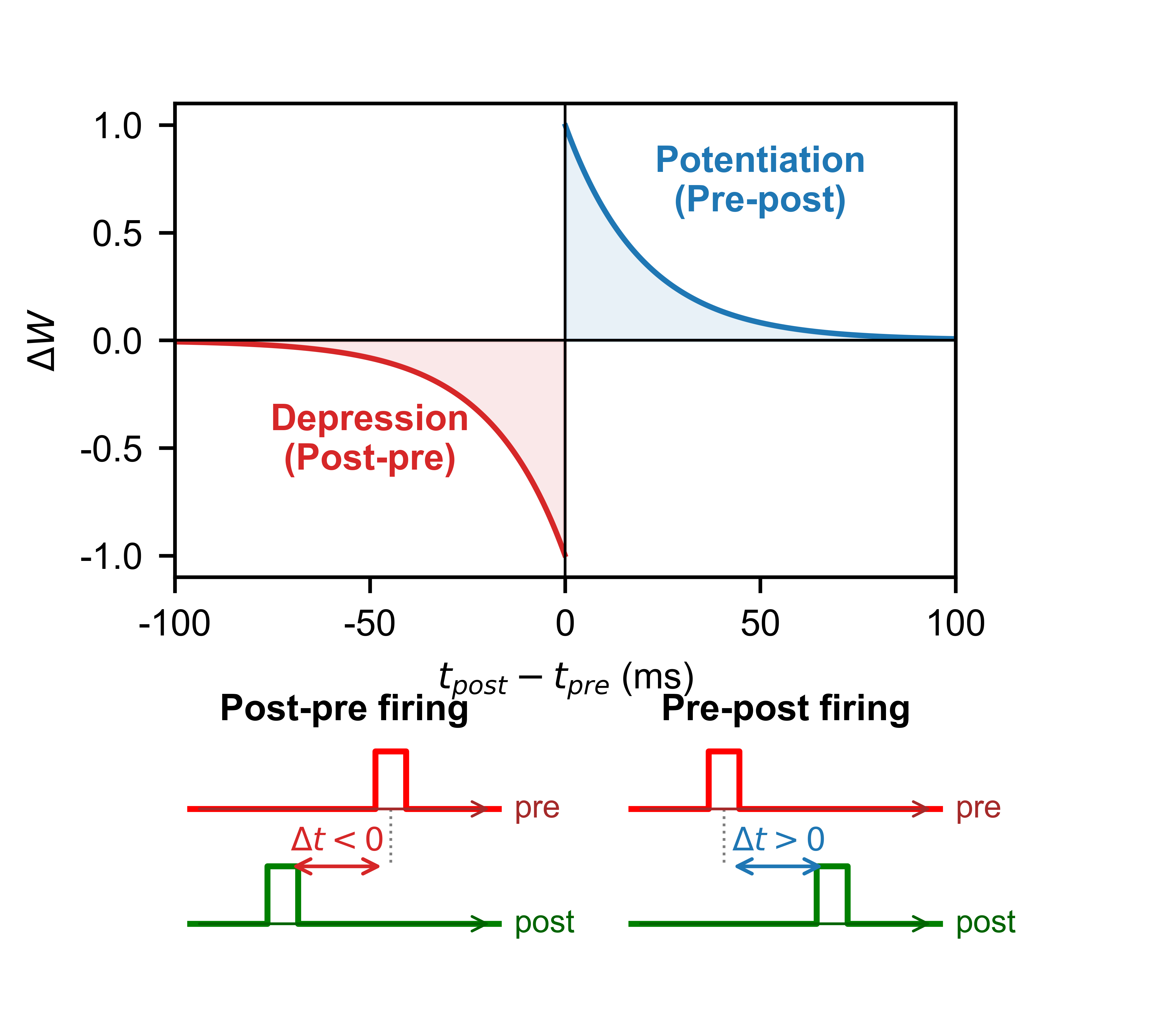}
    \caption{Biological mechanism of STDP.}
    \label{fig:stdp}
\end{figure}

SLDP (\textbf{Fig.~\ref{fig:sldp}}) originates from the concept of biological plasticity, serving as a hardware-friendly reinterpretation of STDP (\textbf{Fig.~\ref{fig:stdp}}). As first established by Bi and Poo \cite{Bi}, traditional STDP is governed by an asymmetric 20-ms time window, where the relative time difference ($\Delta t$) between pre- and post-synaptic spikes strictly determines long-term potentiation (LTP) and long-term depression (LTD). While biologically accurate, replicating this continuous weight update mechanism in hardware inevitably requires the maintenance of temporal states, event traces, and high-precision time accumulation operations. In contrast, SLDP shifts the focus from the timing interval to the \textbf{spatial frequency and repeatability of patterns} observed at specific coordinates. Consequently, learning is redefined from "continuous weight updates" to "reordering of pattern ranks."

This shift fundamentally simplifies the computational architecture. While STDP necessitates dynamic, timing-driven weight updates, SLDP operates primarily through pattern hit counting and address reordering. This allows for the construction of a deterministic feed-forward learning pass. Therefore, SLDP can be interpreted as a methodology that preserves biological inspiration while transforming plasticity into a form optimized for high-density digital hardware.

As summarized in \textbf{Table~\ref{tab:stdp_vs_sldp}}, the differences between the two methods are distinct by criteria such as learning basis, computational complexity, and hardware feasibility. While STDP relies on timing-driven weight updates, SLDP achieves the equivalent learning effect through location/frequency-driven address reordering, resulting in a significantly more streamlined hardware procedure.

\begin{table}[htbp]
\centering
\caption{Comparison between STDP and SLDP}
\label{tab:stdp_vs_sldp}
\renewcommand{\arraystretch}{1.4} 
\begin{tabularx}{\linewidth}{@{} l >{\raggedright\arraybackslash}X >{\raggedright\arraybackslash}X @{}}
\toprule
\textbf{Feature} & \textbf{STDP} & \textbf{SLDP} \\ 
\midrule
\textbf{Learning Basis} & Spike timing-based weight updates & Spatial spike occurrence-based address reordering \\ 
\midrule 
\textbf{Complexity} & Complex (timing calculations \& weight updates) & Simple (frequency-based address sorting) \\ 
\midrule 
\textbf{Hardware Impl.} & Inefficient (needs complex temporal ops \& memory) & Hardware-friendly (achievable via address ranking) \\ 
\midrule 
\textbf{Learning Type} & Gradient-like weight updates & Non-weighted pattern reordering \\ 
\midrule 
\textbf{Synaptic Plasticity} & Time-based weight modification & Memory address relocation \\ 
\bottomrule
\end{tabularx}
\end{table}

\subsubsection{CAM-based SLDP}

The essence of SLDP lies in utilizing CAM not merely as a simple associative search memory, but as a computational primitive that realizes the learning rule itself. As demonstrated by \cite{Li}, utilizing CAM for in-memory processing effectively breaks away from conventional computation. In this study, CAM/CCAM cells (or entries) are functionally interpreted as neuronal units, and the mapping relationship between the local patterns of the input image and the CAM entries is interpreted as synaptic associations. This approach is not a physical replication of biological structures, but rather an engineering model that maps the functions of firing conditions, connection strength, and plasticity to hardware operational procedures.

First, a CAM entry activates its match line based on whether the query pattern matches the stored pattern. This event-based activation functionally corresponds to the firing behavior of a neuron that responds when a threshold condition is met. Consequently, a CAM entry can be viewed as a neuronal unit generating a binary response to an input stimulus. In particular, ternary matching, including don't-care (X) states, provides a tolerance range for input variability, forming a robust response similar to the receptive field characteristics of biological neurons.

Second, the relationship between the input image and the CAM is interpreted from a synaptic perspective. 3$\times$3 local patterns extracted from the image (encoded in 9-bits) are projected onto the CAM address space, and repeated hits of a specific pattern-address pair result in an increase in the corresponding counter value. That is, in this architecture, synaptic strength is implemented not as a real-valued weight, but as a combination of \textbf{"Pattern Address + Cumulative Frequency (Rank)."} Patterns that are observed more frequently acquire higher counts, leading to a greater contribution to decision-making during inference. This provides a functional effect equivalent to traditional positive plasticity (weight reinforcement).

Therefore, the learning process of SLDP is described not as a derivative-based parameter update, but as a sequence of:
\begin{center}
\textit{Pattern Search $\rightarrow$ Match Spike $\rightarrow$ Counter Accumulation $\rightarrow$ Address Reordering/Ranking}
\end{center}

This process corresponds to \textbf{memory-embedded plasticity}, where search, accumulation, and reordering are performed simultaneously within the memory. As demonstrated by \cite{Ambrogio}, performing weight updates directly within the memory (in-situ learning) effectively overcomes the limitations of conventional computation-centric paradigms, which suffer from severe energy overheads caused by transferring data to processors for large-scale, high-precision MAC operations. By fully embedding this plasticity mechanism inside the memory, SLDP fundamentally distinguishes itself from traditional learning frameworks.

\begin{figure*}[h]
    \centering
    \includegraphics[width=\linewidth]{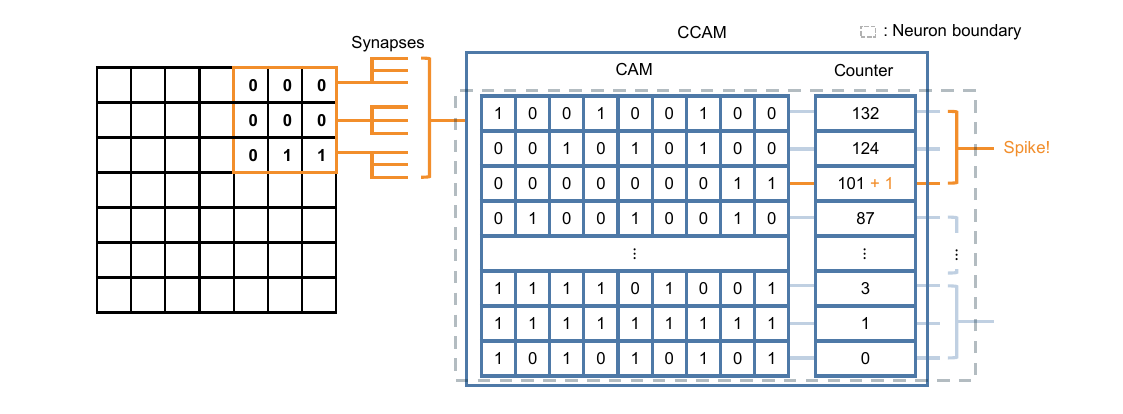}
    \caption{Mechanism of CCAM.}
    \label{fig:ccam}
\end{figure*}

\textbf{Fig.~\ref{fig:ccam}} visually illustrates this mechanism. When a 9-bit pattern extracted from the feature map, is queried to the CAM, a match-line spike occurs at the matching entry, and the corresponding counter is incremented (e.g., from 101 to 102). This count increment signifies an increase in pattern importance, and the accumulated statistics are directly used for rank-to-score decisions in the subsequent inference stage. It should be noted that the final output spike in the reference figure is not involved during learning, whereas counter accumulation is disabled during inference. As a result, the proposed method performs deterministic and reproducible classification without separate MAC accumulations, consistently integrating the learning rule and the hardware operation path within a single CAM framework.

\section{Related Work and Problem Definition}

This section reviews representative software and hardware-level approaches for image classification and underscores the limitations of existing technologies that motivated the development of the proposed FLASCHE framework. The FLASCHE algorithm was evaluated using the MNIST dataset\cite{LeCun_1998} in a software environment, while hardware verification was conducted on an FPGA platform using the Digits dataset\cite{Alpaydin_1998}. Consequently, this section provides a detailed investigation into high-performance learning paradigms and the current landscape of FPGA/Application-Specific Integrated Circuit(ASIC)-based on-chip accelerators to clarify the existing gap between algorithmic accuracy and hardware efficiency.

\subsection{Gradient-based Direct Training for SNN}

In the context of conventional ANNs, hardware-based mathematical optimization techniques have been proposed to overcome the slow convergence speed of traditional backpropagation. For instance, an implementation of the deeply pipelined Broyden-Fletcher-Goldfarb-Shanno Quasi-Newton (BFGS-QN)optimization algorithm on an N-FPGA SUME board for on-site training consumed 78,662 registers and 39,939 Look-Up Table(LUTs). Operating at 250 MHz, this architecture demonstrated up to a 105-fold speedup over Central Processing Unit(CPU) implementations when evaluated on non-image continuous datasets such as UWB antenna and microwave junctions \cite{Liu_2018}. However, because these traditional optimization techniques fundamentally assume differentiable and continuous activation functions, they face inherent structural limitations when applied directly to SNNs that communicate via discrete, non-differentiable spikes.

To address this non-differentiable nature of SNNs, direct training research utilizing surrogate gradients and Backpropagation Through Time (BPTT)-based algorithms has been widely conducted. Numerous studies approaching from an algorithmic perspective propose various optimization methods, such as introducing spatio-temporal error backpropagation, binary activation functions, or specialized models like ReL-PSP and meta-neurons (Meta-LIF) based on 2nd-order dynamics, as well as utilizing spike firing time (Time-to-First-Spike) \cite{Wu_2018, Yin_2017, Cheng_2023, Zhang_2020, Comsa_2020, Sakemi_2023}. Notably, a study applying STBP achieved an outstanding 98.89\% accuracy in algorithmic evaluations, demonstrating the excellence of the approach \cite{Wu_2018}. However, to maintain temporal information and perform backpropagation during the computation process, a large number of time steps (16--100) are required, and depending on the model, complex exponential operations or differential equation processing are involved as structural characteristics. In another study applying backpropagation, a high accuracy of 98.7\% was achieved on MNIST using Integrate-and-Fire (IF) neurons; however, this performance necessitated massive computational overhead, requiring more than 2.4 million synapses and lengthy temporal integrations exceeding 100 time steps \cite{Yu_2022}.

In hardware (e.g., FPGA) implementation studies of gradient-based algorithms, various design directions between resource utilization and system performance (throughput, accuracy) are observed. A study focusing on precise information processing of spike timing achieved a high accuracy of 98.8\% on MNIST, and to implement this structure, 196,043 LUTs and 2,012 mW of power were utilized, with the throughput reported at 3.3 FPS \cite{Kakani_2023}. On the other hand, a study prioritizing the efficiency of hardware resources through automated design space exploration (ADSE) secured an improved throughput of 8,333 FPS with 7,612 LUTs and 180 mW of power, while the MNIST accuracy was reported at 95.8\% \cite{Padovano_2024}. To efficiently manage the computational load required for hardware implementation, these architectures are generally configured as inference-only systems that load pre-trained weights from an offline environment into the chip.

Meanwhile, there are also studies that derive hardware metrics using small-scale or simplified datasets other than MNIST. For example, a study utilized only 114 registers and 135.11 LUTs—the lowest among all analyzed inference hardware—to achieve an extremely high maximum throughput of 50,000,000 FPS \cite{Saric_2020}. However, this study was evaluated on an epilepsy biosignal dataset consisting of a small number of features and 3 output classes, rather than complex visual information like MNIST. When applying non-MNIST datasets where the input dimensions and the required model capacity are relatively small, hardware resource consumption and latency decrease significantly, resulting in numerically high throughput. Therefore, these research results exhibit structural differences in the required hardware computational load and memory configuration compared to models applying standard image datasets (e.g., MNIST).

\subsection{Bio-inspired Learning}

Bio-inspired learning rules, such as STDP, and neuron models like leaky integrate-and-fire (LIF), offer high energy and resource efficiency in neuromorphic hardware implementations due to their event-driven processing and local weight update characteristics. To precisely emulate biological dynamics, several studies have implemented complex neuron models, such as the Izhikevich and adaptive leaky integrate-and-fire (ALIF) models, in hardware. In an implementation combining the Izhikevich model with STDP for on-chip learning on a Cyclone V FPGA, the network was configured for a 25-binary-pixel dataset with 10 output neurons, utilizing 4,750 LUTs, which is the lowest among the analyzed on-chip learning implementations, to achieve a 94\% classification accuracy and an online learning speed of 2 FPS \cite{Lammie_2018}. To optimize the computations of the Izhikevich model, an on-chip learning study applied the coordinate rotation digital computer (CORDIC) algorithm on a Spartan-6 FPGA, which consumed 10,376 LUTs, operated at a maximum frequency of 84.1 MHz, and was evaluated on generating a bimodal weight distribution using internal random spikes \cite{Heidarpur_2019}. Meanwhile, a study utilizing the ALIF model with STDP on an Artix-7 FPGA was configured to perform hardware inference by loading offline-trained weights; targeting the MNIST dataset, it consumed 81,940 LUTs and 0.426 W of power to achieve a 95\% accuracy and a processing throughput of 1,111 FPS \cite{Mishra_2025}.

Other studies have applied algorithmic approximations to optimize hardware resource utilization. An STDP learning architecture based on a Virtex-6 FPGA applied approximate multipliers to implement hardware on-chip learning, consuming 72,755 LUTs, and recorded an 87.7\% accuracy with a learning speed of 16.8 seconds per image (0.0595 FPS) in a 32-way parallel configuration \cite{Wang_2017}. In a reinforcement learning context, hardware on-chip learning was implemented on a Kintex-7 FPGA using multiplier-less LIF neurons and a LUT-based STDP model; targeting a context-dependent dataset with 6 input features, it consumed 34,646 LUTs and 1.91 W of power, demonstrating a 90\% accuracy \cite{Asgari_2020}. Furthermore, a highly optimized multiplier-less LIF model using shift operations on a Virtex-6 FPGA adopted an off-chip learning approach where the network was pre-trained using STDP in software before mapping the fixed weights to hardware, achieving a processing speed of 23,633,957 FPS and an 89\% accuracy on a 25-pixel binary pattern classification task \cite{Farsa_2019}.

To improve learning performance, recent studies have adapted stochastic gradient descent (SGD) and backpropagation algorithms for hardware integration. An event-triggered architecture implemented on a 65-nm Complementary Metal-Oxide-Semiconductor(CMOS) ASIC performed hardware on-chip learning by applying an STDP-based SGD rule to a 256-50-10 multi-layer network. By configuring the network with only 316 neurons and 13,300 synapses, the smallest scale among the evaluated algorithms, it recorded a 90\% accuracy on a down-sampled 16x16 MNIST dataset \cite{Zheng_2018}. In another approach, the HaSiST algorithm was proposed, utilizing a hard sigmoid surrogate gradient to simplify backpropagation complexity. In software simulations, it achieved a 97.5\% accuracy on the MNIST dataset using only 158,800 synapses and 10 time steps, algorithmically resolving the computational burden of backpropagation \cite{Siddique_2023}. Taking a different feedforward approach, our previous work implemented the SLDP algorithm for hardware on-chip learning through a DPIM architecture based on ternary content addressable memory (TCAM). This shallow single-layer structure achieved a learning time of 0.001 ms per image and 3.1 mW of power on the MNIST dataset, recording a 95.69\% accuracy \cite{Kim_2023_SLDP}.

\subsection{Conversion and Temporal Learning}

To bypass the inherent difficulties of directly training SNNs on hardware, methods such as ANN to SNN conversion or temporal encoding have been proposed. At the algorithmic level, ANN-to-SNN conversion utilizing weight and threshold balancing techniques has demonstrated near-lossless accuracy. For instance, a study converting a multi-layer perceptron consisting of 3,194 neurons and 2,392,800 synapses achieved a 98.68\% accuracy on the MNIST dataset within a short latency of 6 to 10 time steps \cite{Diehl_2015}. 

Applying these approaches to physical hardware, it is common to use offline-trained, optimized weights for hardware inference. An architecture applying variable precision and approximate arithmetic on an Arria-10 FPGA implemented an offline-trained model, consuming 4,962 Adaptive Look-Up Table(ALUTs) and 442.32 mW of power, and achieved an accuracy of 98.32\% on the MNIST dataset with a processing speed of 2,939 FPS \cite{Wang_2021}. Similarly, a system implementing a hybrid time- and event-driven updating algorithm on a Zynq ZC706 FPGA loaded offline-trained weights, recording a 97.06\% accuracy in MNIST, though its frame processing speed was limited to 161 FPS \cite{Han_2020}. Both systems operate exclusively as inference-only accelerators devoid of on-chip learning capabilities. To further optimize hardware logic utilization, a study converting an offline-trained network into a spatio-temporal binary neural network (STBNN) recorded a 98.0\% accuracy on MNIST, but required 50 time steps and a large 1.79 million synapse operations to process temporal spike trains \cite{Qiao_2020}.

Temporal learning methods that directly exploit the exact timing or sequence of spikes to increase information density have also been explored. An attempt to implement on-chip learning by applying the supervised tempotron rule on a Virtex-7 FPGA consumed 13,861 LUTs and operated at 178 MHz; however, the evaluation was restricted to a simplified task classifying pixels using 4 input features \cite{Zhang_G_2020}.At the algorithmic level, a temporal backpropagation (TBP) study achieved a 97.96\% accuracy on MNIST using 269,960 synapses \cite{Comsa_2020}, and a study combining a time-to-first-spike (TTFS) encoding scheme recorded an approximate 98\% accuracy \cite{Sakemi_2023}. However, while the TBP approach requires the integration of fine time intervals over 100 time steps, the TTFS encoding scheme inherently introduces inference delays while waiting for spike generation; both of these characteristics present structural barriers to low-latency hardware implementation.

\subsection{Inference Accelerators}

To circumvent the hardware overhead and complexity associated with on-chip learning, a distinct branch of research focuses exclusively on inference accelerators. By treating the SNN solely as an execution engine for offline-trained models, these architectures achieve good performance metrics. For example, a multiplier-less inference accelerator loading 10-bit fixed-point weights evaluated on the simplified 8x8 Digits dataset consumed 56,003 total LUTs (equivalent to 2.8 LUTs per synapse) at 135.073 MHz, achieving a high throughput of 428,803 FPS (9.44 Giga Synaptic Operations Per Second, GSOPS) \cite{Siddique_2023}. DeepFire2, an inference-only convolutional SNN accelerator on a VCU118 FPGA, operated at 600 MHz, the highest frequency among the reviewed inference accelerators, and consumed 8.8k LUTs to achieve a high throughput of 79,000 FPS and a 99.2\% accuracy on MNIST \cite{Aung_2023}. Skydiver, utilizing a channel-balanced workload schedule (CBWS) on an XC7Z045 FPGA, consumed 45,986 LUTs and achieved 22,600 FPS, requiring only 42.4 $\mu$J of energy per image prediction \cite{Chen_2022}.

Further optimizations to improve inference efficiency have focused on routing architectures and emerging memory technologies. An inference accelerator on an Artix-7 FPGA combined an ALIF neuron with a time-division multiplexing (TDM) routing scheme, consuming 0.426 W of power to achieve an inference delay of 0.9 ms and 0.383 mJ of energy per image \cite{Mishra_2025}. A hardware-oriented Design Space Exploration(DSE) framework applied to an FPGA-based inference accelerator minimized resource utilization to just 7,612 logic cells, achieving a latency of 120 $\mu$s per image and 180 mW of power \cite{Padovano_2024}. Beyond standard digital logic, a hardware-based SNN architecture employing thin-film transistor (TFT) flash memory cells as synaptic devices achieved a 99.3\% accuracy, the highest among the evaluated inference accelerators, and executed forward propagation with an ultra-low energy consumption of approximately 100 fJ per spike \cite{Irmak_2021}.

\subsection{On-chip Learning Accelerators and Adaptive Systems}

To overcome the environmental adaptation limitations of the inference-only accelerators discussed previously, research on on-chip learning accelerators has emerged, enabling direct weight updates within the hardware without relying on external servers or offline training. 

To reduce the memory and computational overhead incurred when implementing complex backpropagation algorithms on hardware, a system applying a simplified backpropagation algorithm that utilizes only the sign of the error for weight updates was proposed  \cite{Kim_2021}. Employing TFT flash memory cells, this study introduced a pulse scheme that divides the entire learning process into three phases to repeatedly apply the same input data, thereby eliminating the memory usage required to store spike counts, achieving an on-chip learning speed of 833.3 FPS and a 94\% accuracy on MNIST. As previously mentioned in Section 1.2, the Hard Sigmoid SNN Training (HaSiST) algorithm was implemented as a hardware on-chip learning engine targeting a Virtex-6 FPGA. By applying a train-while-constrain (TWC) approach to prevent data overflow, this engine consumed only 3,892 total registers, the lowest among all reviewed on-chip learning studies. Furthermore, operating at 50 MHz, it achieved an accuracy of over 95.6\% while demonstrating the highest on-chip learning speed of 2,380,952 FPS for training iterations \cite{Siddique_2023}.

To further optimize on-chip learning efficiency and speed, an asynchronous SNN processor (ANP-I) fabricated in a 28-nm CMOS ASIC process implemented the sparse target propagation (S-TP) algorithm. By employing target window (TW) selection and a hierarchical update skip (HUS) mechanism in a 210 MHz environment, it consumed only 56.8 mW of power, the lowest among the investigated on-chip learning accelerators. It performed on-chip learning at 71,324 FPS, limiting the learning energy to 40.8 nJ per sample with 96.0\% accuracy on N-MNIST \cite{Zhang_J_2024}.

For edge applications such as voice recognition, on-chip learning has also been implemented using commercial neuromorphic processors. A system utilizing the BrainChip Akida System on a Chip (SoC), capable of operating at 300 MHz, the highest frequency among the reviewed on-chip learning accelerators, and a Raspberry Pi CM4, performed few-shot on-chip learning by modifying the last layer of a keyword recognition network targeted at the Google Speech Command dataset. It recorded an accuracy of 91.73\%, exhibiting a latency of 1.5 ms per keyword and a power consumption of <250 mW \cite{Putra_2025}. Furthermore, novel on-chip learning rules have been successfully applied in ultra-low-power medical domains. An accelerator based on a Zybo Z7-20 (Xilinx Zynq-7000 SoC) FPGA implemented the e-prop algorithm to train on the MIT-BIH arrhythmia dataset, consuming 4,921 registers and 30,975 LUTs. This system operated at 25 MHz and required only 62 mW of power, achieving a 91.4\% classification accuracy and demonstrating real-time adaptive learning capabilities for wearable medical devices \cite{Mao_2025}.

\begin{table*}[htbp]
\centering
\caption{Comparison of SNN Algorithms on MNIST}
\label{tab:alg_mnist}
\footnotesize

\begin{tabularx}{\textwidth}{@{} p{12mm} c p{18mm} c c >{\raggedright\arraybackslash}X r r l c @{}}
\toprule
\textbf{Reference} & \textbf{\shortstack{Acc.\\{[\%]}}} & \textbf{Algorithm} & \textbf{\shortstack{ANN to\\SNN}} & \textbf{\shortstack{Use\\Backpr.}} & \textbf{Architecture} & \textbf{Synapses} & \textbf{Neurons} & \textbf{Neuron Type} & \textbf{\shortstack{\# Time\\Steps}} \\ \midrule
\cite{Diehl_2015} & 98.68 & STDP & O & O & MLP (784-1200-1200-10) & 2,392,800 & 3,194 & IF & 6-10 \\ 
\cite{Yin_2017} & 98.70 & STE-BP & X & O & MLP (784-1024-1024-10) & 1,861,632 & 2,842 & LIF & 16 \\ 
\cite{Wu_2018} & \textbf{98.89} & STBP & X & O & MLP (784-800-10) & 635,200 & 1,594 & LIF & 30 \\ 
\cite{Qiao_2020} & 98.0 & STBNN & O & O & MLP (784-1000-1000-10) & 1,794,000 & 2,794 & rate-coded IF & 50 \\ 
\cite{Zheng_2018} & 90 & Sup. STDP & X & O & 256-50-10 & \textbf{13,300} & \textbf{316} & modified IF & - \\ 
\cite{Comsa_2020} & 97.96 & TBP & X & O & FC (784-340-10) & 269,960 & 1,134 & SRM & 100 s \\ 
\cite{Zhang_2020} & 98.1 & TBP & X & O & FC (784-800-10) & 317,600 & 1,594 & ReL-PSP & 100 \\ 
\cite{Yu_2022} & 98.7 & BP & O & O & - & >2.4 M & - & IF & 100 s \\ 
\cite{Siddique_2023} & 97.5 & HaSiST & O & O & FC (784 - 200 - 10) & 158,800 & 994 & LIF & 10 \\ 
\cite{Sakemi_2023} & $\sim$98 & *TTFS+SGD & X & O & FC (784-400-10) and CNN & 317,600 & 1,194 & LIF & TTFS \\ 
\cite{Cheng_2023} & 98.63 & Meta-LIF & X & O & LeNet-5 CNN & 640,000 & - & LIF & 5$\sim$10 \\ 
\cite{Kim_2023_SLDP} & 95.69 & SLDP & X & X & 28x28x1 - Conv(2x2, 4) & 1,125,000 & 25,000 & CAM & - \\ 
\textbf{Proposed} & 97.97 & FLASCHE & X & X & 28x28x1 - Conv(2x2, 12) - MaxPool(2x2, s=2) - Conv(3x3, 96) & 864,000 & 96,000 & CAM & \textbf{1} \\ 
\bottomrule
\end{tabularx}
\vspace{1ex}
\raggedright
*TTFS: Time-to-First-Spike \\
\end{table*}

\begin{table*}[htbp]
\centering
\caption{FPGA Inference (HW)}
\label{tab:hardware_comparison}
\footnotesize
\setlength{\tabcolsep}{2.5pt} 
\begin{tabularx}{\textwidth}{@{} p{16mm} p{12mm} p{15mm} p{9mm} p{12mm} p{18mm} p{14mm} p{12mm} p{14mm} p{13mm} p{12mm} >{\raggedright\arraybackslash}X @{}}
\toprule

\textbf{Reference} & \textbf{\shortstack{Acc.\\{[\%]}}} & \textbf{Algorithm} & \textbf{\shortstack{ANN to\\SNN}} & \textbf{\shortstack{Use\\Backpr.}} & \textbf{\shortstack{Max.\\throughput\\{[FPS]}}} & \textbf{\shortstack{Neuron\\Type}} & \textbf{\shortstack{Total\\regs}} & \textbf{\shortstack{Total\\LUTs}} & \textbf{\shortstack{Max. Freq\\{[MHz]}}} & \textbf{\shortstack{Power\\{[mW]}}} & \textbf{Platform} \\ \midrule
\cite{Farsa_2019} & 89 & STDP & X & X & 23,633,957 $^{\dagger}$ & e-LIF & 1,023 & 11,339 & 189 & - & Virtex 6 \\ 
\cite{Wang_2021} & 98.32 & Backpr. & O & O & 2,939 & e-LIF & 13,050 & 4,962 & 250 & 442.32 & Arria-10 \\ 
\cite{Han_2020} & 97.06 & Backpr. & O & O & 161 & e-LIF & 7,309 & 5,381 & 200 & 477 & Zynq ZC706 \\ 
\cite{Saric_2020} & 95.14 & Backpr. & X & O & \textbf{50,000,000} $^{\dagger}$ & Sigmoid & \textbf{114} & \textbf{135.11} & 50 & - & Altera D2-115 \\ 
\cite{Siddique_2023}\newline(TWC) & >98\newline(95.62) & HaSiST & O & O & 428,803 & LIF & 3,892 & 56,003 & 135.1 & - & Virtex 6 \\ 
\cite{Irmak_2021} & \textbf{99.3} & - & - & X & 45,000 & LIF & 37,698 & 31,093 & 100 & 2,674 & Zynq 7020 \\ 
\cite{Aung_2023} & 99.2 & Backpr. & O & O & 79,000 & IF & - & 8,800 & \textbf{600} & 7,700 & UltraScale+ \\ 
\cite{Mishra_2025} & 95 & STDP & X & X & 1,111 & Adap. LIF & 10,204 & 81,940 & 100 & 426 & Artix 7 \\ 
\cite{Kakani_2023} & 98.8 & TSSL-BP* & X & O & 3.3 & LIF & 172,011 & 196,043 & 80 & 2,012 & UltraScale \\ 
\cite{Chen_2022} & 98.5 & - & - & - & 22,600 & IF & 20,544 & 45,986 & 200 & 960 & XC7Z045 \\ 
\cite{Padovano_2024} & 95.8 & Backpr. & X & O & 8,333 & LIF & - & 7,612 & 100 & 180 & PYNQ-Z2 \\ 
\textbf{Proposed} & 99.33 & FLASCHE & X & X & 133,333 & CAM & 36,896 & 46,796 & 50 & \textbf{171} &Zybo Z7-20 \\ 
\bottomrule
\end{tabularx}

\vspace{1ex}
\raggedright
* TSSL-BP: Temporal Spike Sequence Learning via Backpropagation \\
* TWC (train-while-constrain): Hardware-friendly constraints such as fixed-point/overflow prevention \\
$^{\dagger}$ are evaluated on non-image data formats rather than standard image frames \\
\textbf{Data info:} \\
\cite{Farsa_2019}: 25 binary input pixels and one neuron for binary (X and O) classification. \\
\cite{Saric_2020}: small number of features and 3 output classes. \\
\cite{Wang_2021, Han_2020, Irmak_2021, Aung_2023, Mishra_2025, Kakani_2023, Chen_2022, Padovano_2024}: MNIST \\
\cite{Siddique_2023}, \textbf{Proposed}: Digits
\end{table*}

\begin{table*}[htbp]
\centering
\caption{FPGA online learning (and inference, HW)}
\label{tab:fpga_online_learning}
\footnotesize
\setlength{\tabcolsep}{2.5pt}

\begin{tabularx}{\textwidth}{@{} p{16mm} p{10mm} >{\raggedright\arraybackslash}X p{9mm} p{12mm} p{16mm} p{14mm} p{12mm} p{14mm} p{13mm} p{12mm} >{\raggedright\arraybackslash}X @{}}
\toprule
\textbf{Reference} & \textbf{\shortstack{Acc.\\{[\%]}}} & \textbf{Algorithm} & \textbf{\shortstack{ANN to\\SNN}} & \textbf{\shortstack{Use\\Backpr.}} & \textbf{\shortstack{Learning\\speed\\{[FPS]}}} & \textbf{\shortstack{Neuron\\Type}} & \textbf{\shortstack{Total\\regs}} & \textbf{\shortstack{Total\\LUTs}} & \textbf{\shortstack{Max. Freq\\{[MHz]}}} & \textbf{\shortstack{Power\\{[mW]}}} & \textbf{Platform} \\ \midrule
\cite{Wang_2017} & 87.7 & STDP & X & X & 0.0595 & LIF & 51,057 & 72,755 & 120 & - & Virtex 6 \\ 
\cite{Liu_2018} & 98 & BFGS-QN & X & O & - & - & 78,662 & 39,939 & 250 & 2,137 & N-FPGA SUME \\ 
\cite{Asgari_2020} & 90 & STDP & X & X & 12,987 & LIF & 5,088 & 34,646 & 143 & 1,910 & Kintex-7 \\ 
\cite{Zhang_G_2020} & 96 & Tempotron & X & X & 1,736,473 & LIF & 5,486 & 13,861 & 178 & - & Virtex 7 \\ 
\cite{Heidarpur_2019} & - & STDP & X & X & - & Izhikevich & 7,088 & 10,376 & 84.1 & 71/Ne. & Spartan-6 \\ 
\cite{Lammie_2018} & 94 & STDP & X & X & 2 & Izhikevich & 8,250 & \textbf{4,750} & - & - & Cyclone V \\ 
\cite{Siddique_2023}\newline(TWC) & >98\newline(95.62) & Backpr. & O & O & \textbf{2,380,952} & HaSi & \textbf{3,892} & 56,003 & 50 & - & Virtex 6 \\ 
\cite{Kim_2021} & 94 & Backpr. & X & O & 833.3 & IF & - & - & - & - & - \\ 
\cite{Mao_2025} & 91.4 & e-prop & X & - & - & IF, LIF & 4,921 & 30,975 & 25 & 62 & Zynq-7000 \\ 
\cite{Zhang_J_2024} & 96.0 & S-TP & X & O & 71,324 & LIF, IF & - & - & 210 & \textbf{56.8} & 28-nm ASIC \\ 
\cite{Putra_2025} & 91.73 & Backpr. & O & O & - & LIF & - & - & \textbf{300} & <250 & Akida SoC, RasPi \\ 
\textbf{Proposed} & \textbf{99.33} & FLASCHE & X & X & 208,333 & CAM & 36,896 & 46,796 & 50 & 171 &Zybo Z7-20 \\ 
\bottomrule
\end{tabularx}

\vspace{1ex}
\raggedright
* Acc. aa(bb): ANN mode accuracy (SNN mode accuracy) \\
* TWC (train-while-constrain): Hardware-friendly constraints such as fixed-point/overflow prevention \\
\textbf{Data info:} \\
\cite{Lammie_2018}: 25 binary input pixels and 10 neurons for digits classification. \\
\cite{Zhang_G_2020}: 4 input features for classifying an input pixel into Red, Green, or Blue. \\
\cite{Saric_2020}: A small number of features and 3 output classes. \\
\cite{Heidarpur_2019}: No dataset is used. The system uses STDP for bimodal distribution. \\
\cite{Wang_2017}, \cite{Kim_2021}: MNIST \\
\cite{Asgari_2020}: context-dependent task with a relatively small number of input features. \\
\cite{Liu_2018}: 6-30-2 UWB antenna set and an 8-15-8 dataset, using Quasi-Newton optimization. \\
\cite{Mao_2025}: MIT-BIH \\
\cite{Zhang_J_2024}: N-MNIST \\
\cite{Putra_2025}: Google Speech Command \\
\cite{Siddique_2023}, \textbf{Proposed}: Digits
\end{table*}

\subsection{Problem Definition}

The extensive review of existing literature reveals a clear structural tension between achieving high algorithmic accuracy and maintaining hardware efficiency in SNNs. While offline-trained inference accelerators successfully achieve high throughput and small area overhead, they inherently lack the on-chip plasticity required for edge Artificial Intelligence (AI) systems to adapt to dynamic environments. However, integrating on-chip learning capabilities introduces severe computational bottlenecks that degrade accuracy.

Most high-performance learning paradigms, including STBP and surrogate gradient methods, rely heavily on differentiation-based optimization. In the spiking domain, addressing the discrete and non-differentiable nature of spikes necessitates complex surrogate functions and BPTT mechanisms. This reliance on gradient descent and temporal unrolling across multiple time steps imposes several intrinsic hardware limitations:

\begin{itemize}
    \item Extensive MAC resource consumption dictated by the calculation of gradients and chain-rule derivatives.
    \item Prohibitive power and energy overheads resulting from high-precision arithmetic operations and frequent memory accesses required to store intermediate states or spike histories.
    \item Substantial area expansion when mapped to physical hardware architectures, making it unsuitable for highly resource-constrained edge devices.
    \item High processing latency, often exacerbated by the requirement of tens to hundreds of time steps for temporal integration, severely restricting real-time processing capabilities.
\end{itemize}

These sources of complexity make efficient on-chip learning nearly impossible to realize on resource-constrained edge platforms. Consequently, there is a pressing need for an innovative learning framework that eliminates the requirement for differentiation and temporal unrolling, while remaining intrinsically compact and hardware-friendly. 

The proposed FLASCHE framework is designed to address this gap. By operating in a single time step and substituting gradient-based updates with a differentiation-free, location-dependent plasticity rule, it aims to achieve a good balance between state-of-the-art accuracy, ultra-high processing throughput, and minimal hardware overhead.

\section{Proposed FLASCHE Framework}

\begin{figure*}[t]
    \centering

    \begin{minipage}{\textwidth}
        \centering
        \includegraphics[width=0.8\textwidth]{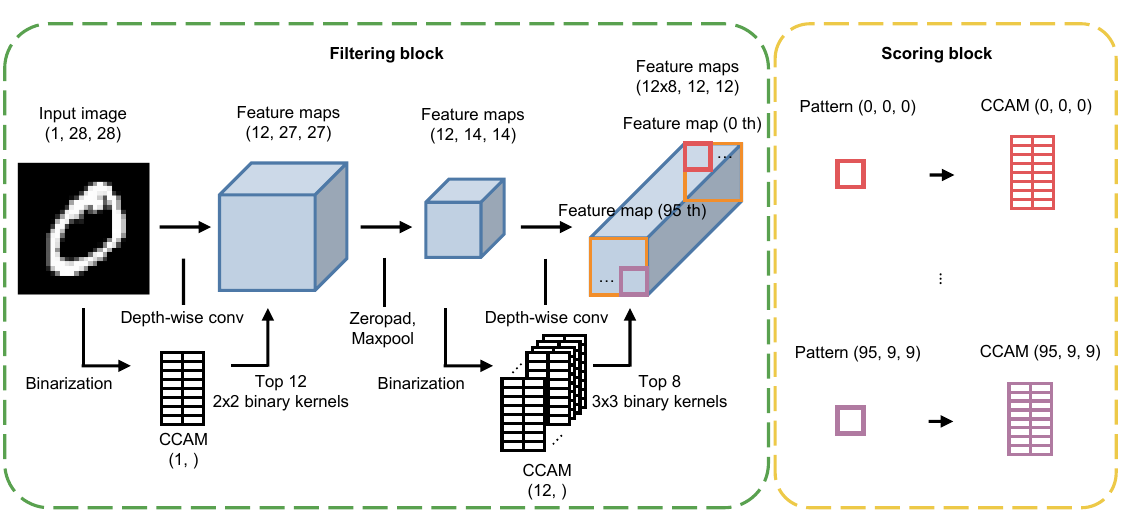}
        \caption{The proposed FLASCHE Training pipeline architecture.}
        \label{fig:training_pipeline}
    \end{minipage}
    
    \vspace{1cm}

    \begin{minipage}{\textwidth}
        \centering
        \includegraphics[width=0.8\textwidth]{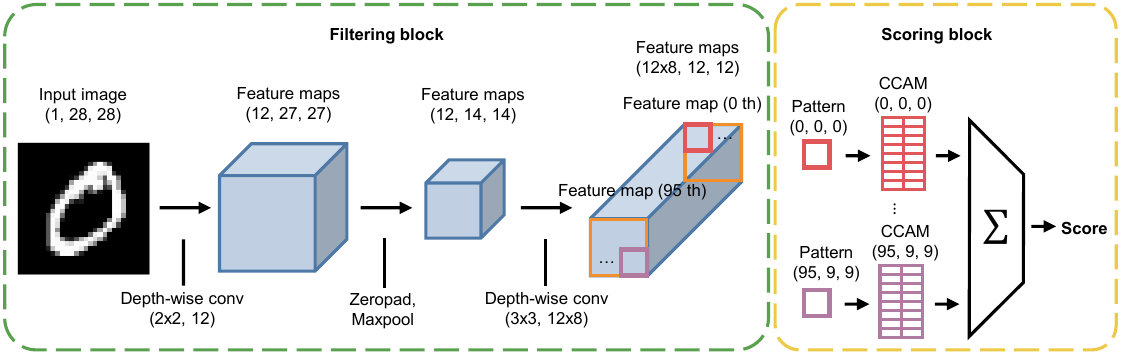}
        \caption{The proposed FLASCHE Inference pipeline architecture.}
        \label{fig:inference_pipeline}
    \end{minipage}
\end{figure*}

The proposed FLASCHE is a two-stage feed-forward learning and inference architecture operating on a CAM based DPIM framework. The pipeline consists of two primary components: the \textbf{Filtering Block}, which performs hierarchical feature extraction, and the \textbf{Scoring Block}, which executes pattern-based learning and inference using CCAM. The processing flow of the input image in each block during learning is illustrated in \textbf{Fig.~\ref{fig:training_pipeline}}, while the corresponding inference-time flow is shown in \textbf{Fig.~\ref{fig:inference_pipeline}}. The main difference between the training and inference is in the scoring block. In the training pipeline, scoring block counts the matches corresponding to each location and sorts the result to provide higher scores to the most frequent patterns. For the inference pipeline, patterns are provided with a score that was assigned in the training session and these scores for an image is summed up to provide the likelihood score for a particular class. The highest scoring class is determined to be the predicted result. Note that depth-wise kernels in the figures are binarized values that correspond to location dependent spikes and the feature maps retain the quantization level of the input image. The binary values are trained in the CAM and the feature maps ensures hierarchical feature extraction for high resolution images. This hybrid structure enables a compact CAM structure and allows scaling to larger images.

\subsection{Overall Pipeline (Training and Inference)}

\begin{algorithm}[h]
\caption{Shared Functions for FLASCHE}
\label{alg:shared_funcs}
\footnotesize
\begin{algorithmic}[1]
\Procedure{UpdateAndSelect}{$CAM, M, \theta, k$}
  \State $CAM \gets \textsc{CCAMCount}(CAM, M, \theta)$
  \State $F \gets \textsc{TopFilter}(CAM, k)$
  \State \Return $(CAM, F)$
\EndProcedure
\Procedure{FilterBlock}{$M, CAM_e, CAM_c, \theta_e,\theta_c, k_e,k_c$} 
  \State $(CAM_e, F_e) \gets \textsc{UpdateAndSelect}(CAM_e, M, \theta_e, k_e)$
  \State $M \gets \textsc{MinMaxScaling}(\textsc{MaxPool}(\textsc{ZeroPad}(M \odot F_e)))$
  \State $(CAM_c, F_c) \gets \textsc{UpdateAndSelect}(CAM_c, M, \theta_c, k_c)$
  \State $M \gets \textsc{MinMaxScaling}(M \odot F_c)$
  \State \Return $(M, CAM_e, CAM_c, F_e, F_c)$
\EndProcedure
\Procedure{FilterBlockInfer}{$x, F_e, F_c$}
  \State $M \gets \textsc{MinMaxScaling}(\textsc{MaxPool}(\textsc{ZeroPad}(x \odot F_e)))$
  \State $M \gets \textsc{MinMaxScaling}(M \odot F_c)$
  \State \Return $M$
\EndProcedure

\algstore{functionsalg}
\end{algorithmic}
\normalsize
\end{algorithm}

\begin{algorithm}[h]
\caption{Shared Functions for FLASCHE (continued)}
\footnotesize
\begin{algorithmic}[1]
\algrestore{functionsalg}
\Procedure{Binarize}{$M,\theta$}
  \State \textbf{input:} feature map $M\in\Nzero^{N\times H\times W}$, $\theta\in\N$
  \State \textbf{output:} $B\in\{0,1\}^{N\times H\times W}$
  \For{$n, h, w \gets 0$ to $N-1, H-1, W-1$}
    \If{$M[n,h,w] > \theta$}
      \State $B[n,h,w] \gets 1$
    \Else
      \State $B[n,h,w] \gets 0$
    \EndIf
  \EndFor
  \State \Return $B$
\EndProcedure
\Procedure{CCAMCount}{$CAM, M, \theta$}
  \State \textbf{given} pattern size $l\in\{2,3\}$
  \State \textbf{input:} $CAM\in\Nzero^{N\times 2^{l^2}}$, $M\in\Nzero^{N\times H\times W}$, $\theta\in\N$
  \State \textbf{output:} $CAM\in\Nzero^{N\times 2^{l^2}}$

  \State Initialize $B\in\{0,1\}^{N\times H\times W}\gets 0$,
  $pattern\in\{0,1\}^{l^2}\gets 0$,
  $p\in\{0,1,\dots,2^{l^2}-1\}\gets 0$
  \State $B \gets \textsc{Binarize}(M,\theta)$

  \For{$n, h, w \gets 0$ to $N-1, H-l, W-l$}
    \State $pattern \gets \textsc{Flatten}\big(B[n,\,h:h+l-1,\,w:w+l-1]\big)$
    \State $p \gets \textsc{BinToDec}(pattern)$
    \State $CAM[n,p] \gets CAM[n,p] + 1$
  \EndFor
  \State \Return $CAM$
\EndProcedure
\end{algorithmic}
\end{algorithm}

\begin{algorithm}[h]
\caption{Training}
\label{alg:training_simplified}
\footnotesize
\begin{algorithmic}[1]
\Require $C,k_e,k_c,\theta_e,\theta_c,\theta_s\in\N$, dataset $D=\{D_c\}_{c=1}^{C}$
\Ensure $F_e,F_c$ and $CAM_e,CAM_c,CAM_s$

\State Initialize $F_e,F_c$ and $CAM_e,CAM_c,CAM_s \gets 0$
\For{$c \gets 1$ to $C$}
  \ForAll{$x \in D_c$}
    \State $M \gets x$
    \State $(M, CAM_e^{c}, CAM_c^{c}, F_e^{c}, F_c^{c}) \gets \textsc{FilterBlock}(M, CAM_e^{c}, CAM_c^{c}, \theta_e,\theta_c, k_e,k_c)$
    \State $CAM_s^{c} \gets \textsc{CCAMCountSpatial}(CAM_s^{c}, M, \theta_s)$
  \EndFor
\EndFor
\State \textbf{sort} patterns in $CAM_s$
\end{algorithmic}
\normalsize
\end{algorithm}

\begin{algorithm}[h]
\caption{Inference}
\label{alg:inference_simplified}
\footnotesize
\begin{algorithmic}[1]
\Require $C,k_s,\theta_s\in\N$, $F_e,F_c$, sorted $CAM_s$, test sample $x$
\Ensure prediction $P$

\State $CAM_s' \gets CAM_s[:,:,:,:,0:k_s-1]$
\State $S \gets \mathbf{0} \in \mathbb{N}^C$
\For{$c \gets 1$ to $C$}
  \State $M \gets \textsc{FilterBlockInfer}(x, F_e^{c}, F_c^{c})$
  \State $S_c \gets \textsc{Scoring}(CAM_s'^{c}, M, \theta_s)$
\EndFor
\State $P \gets \arg\max_{c} S_c$
\end{algorithmic}
\normalsize
\end{algorithm}

The FLASCHE framework eliminates complex gradient-based updates in favor of pattern-driven statistics. We define a CCAM array that has been trained using training data belonging to a class as a learning group. During inference, each image is searched in parallel with all learning groups that have been trained. The overall flow for a training algorithm and an inference algorithm for a single learning group are presented as pseudo code in \textbf{Algorithm 1-4}.

\subsection{Top-Filter Selection}

\begin{figure}[H]
    \centering
    \includegraphics[width=\columnwidth]{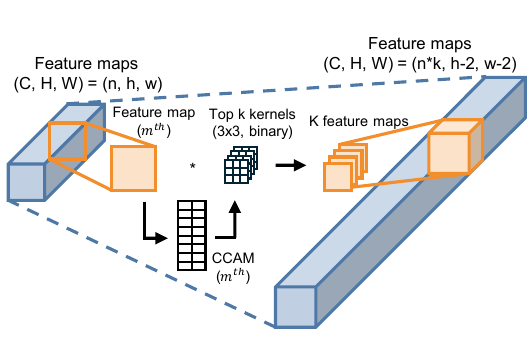}
    \caption{Top-Filter selection mechanism (a).}
    \label{fig:top_filter_selection_feat}
    \end{figure}
    \hfill
    \begin{figure}[h]
    \centering
    \includegraphics[width=\columnwidth]{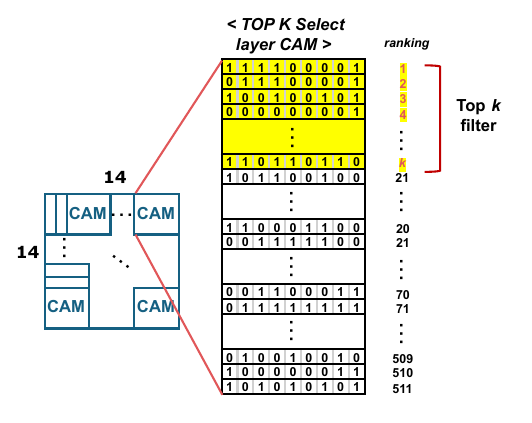}
    \caption{Top-Filter selection mechanism (b).}
    \label{fig:top_filter_selection_cam}
\end{figure}

FLASCHE improves discriminative power while reducing redundant computations through a \textbf{top-Filter selection} mechanism. During the training of a specific class, the CCAM identifies the $k$ most frequent binary patterns ($2 \times 2$ or $3 \times 3$) for each channel and uses them as depth-wise convolution kernels. The process by which the top filters are selected for one channel from the feature maps and then used to perform depth-wise convolution is illustrated in \textbf{Fig.~\ref{fig:top_filter_selection_feat}}. In addition, \textbf{Fig.~\ref{fig:top_filter_selection_cam}} illustrates how the top filters are selected in the CAM. The ranking order is determined at the final stage of the top-filter selection when the CAM is sorted according to the hit counts.

\begin{algorithm}[H]
\caption{TopFilter}
\label{alg:topfilter}
\footnotesize
\begin{algorithmic}[1]
\Procedure{TopFilter}{$CAM, k$}
  \State \textbf{given} pattern size $l\in\{2,3\}$
  \State \textbf{input:} $CAM\in\Nzero^{N\times 2^{l^2}}$, $k\in\N$
  \State \textbf{output:} $F\in\{0,1\}^{N\times k\times l\times l}$

  \State Initialize $pidx[0{:}k\!-\!1]\in\{0,1,\dots,2^{l^2}-1\}\gets 0$
  \State Initialize $top\_patterns\in\{0,1\}^{k\times l^2}\gets 0$

  \For{$n \gets 0$ to $N-1$}
    \State $pidx \gets \textsc{TopKIndices}(CAM[n,:], k)$
    \For{$i \gets 0$ to $k-1$}
      \State $top\_patterns[i] \gets \textsc{DecToBin}(pidx[i])$
      \State $F[n,i,:,:] \gets \textsc{Reshape}(top\_patterns[i],\, l,\, l)$
    \EndFor
  \EndFor
  \State \Return $F$
\EndProcedure
\end{algorithmic}
\normalsize
\end{algorithm}

\subsection{Hierarchical Feature Extraction}
\subsubsection{Edge Filtering (1st Stage)}
Instead of utilizing static kernels as in SLDP, FLASCHE dynamically learns $2 \times 2$ binary edge filters from the input data. Each feature map is convolved (summed) with its corresponding top-$k$ edge filters, creating activation maps that emphasize structural orientations learned directly from the dataset. The top-$k$ selection occurs after the input training dataset is evaluated. Although this operation can occur in batches, this would create different top-$k$ results for the batches and would require further processing to produce a unified filter set. 

\subsubsection{Curve Filtering (2nd Stage)}
Curve filtering synthesizes higher-order features by applying $3 \times 3$ binary filters to the edge feature maps. These filters are selected based on their statistical frequency, enabling the representation of complex curvatures without floating-point arithmetic. The curve filters are trained and top filters are selected in the same manner as the edge filter. The convolution is applied to the edge feature map generated using the selected top-$k$ edge filter.

\subsection{CAM-based Scoring}
\begin{figure}[h]
    \centering
    \includegraphics[width=\columnwidth]{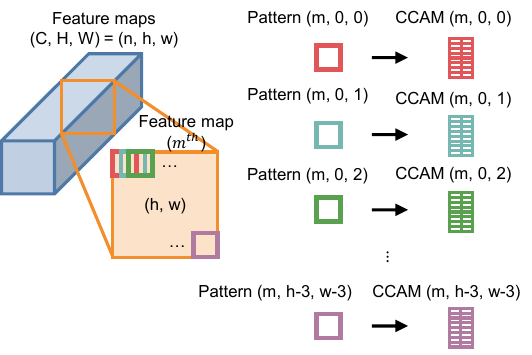}
    \caption{Concept of CAM-based scoring and pattern matching (a).}
    \label{fig:scoring_concept_feat}
    \end{figure}

\begin{figure}[h]
    \centering
    \includegraphics[width=\columnwidth]{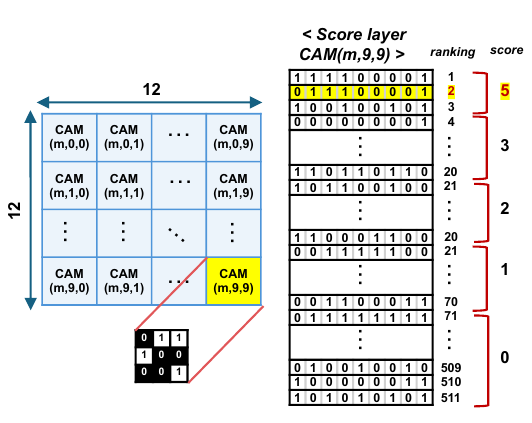}
    \caption{Concept of CAM-based scoring and pattern matching (b).}
    \label{fig:scoring_concept_cam}
    \end{figure}

The feature maps generated after filtering are passed to the \textbf{Scoring Block} for class similarity determination. \textbf{Fig.~\ref{fig:scoring_concept_feat}} illustrates how the feature maps are learned in the CCAM within the Scoring Block. Each of the pattern location is mapped to its respective CCAM to measure pattern frequency at the particular location. In addition, \textbf{Fig.~\ref{fig:scoring_concept_cam}} illustrates how learning on the feature map is carried out within the CAM. The figure illustrates an example of score assignment for the sorted ranking of patterns. For example if the pattern of the feature map at a particular location matches the second most frequent pattern for that location, it is assigned a score of 5.

    \hfill

\begin{algorithm}
\caption{Scoring}
\label{alg:scoring}
\footnotesize
\begin{algorithmic}[1]
\Procedure{CCAMCountSpatial}{$CAM, M, \theta$}
  \State \textbf{given} pattern size $l=3$
  \State \textbf{input:} $CAM\in\Nzero^{N\times (H-2)\times (W-2)\times 2^{l^2}}$, $M\in\Nzero^{N\times H\times W}$, $\theta\in\N$
  \State \textbf{output:} $CAM\in\Nzero^{N\times (H-2)\times (W-2)\times 2^{l^2}}$

  \State Initialize $B\in\{0,1\}^{N\times H\times W}\gets 0$,
  $pattern\in\{0,1\}^{l^2}\gets 0$,
  $p\in\{0,1,\dots,2^{l^2}-1\}\gets 0$
  \State $B \gets \textsc{Binarize}(M,\theta)$

  \For{$n, h, w \gets 0$ to $N-1, H-l, W-l$}
    \State $pattern \gets \textsc{Flatten}\big(B[n,\,h:h+l-1,\,w:w+l-1]\big)$
    \State $p \gets \textsc{BinToDec}(pattern)$
    \State $CAM[n,h,w,p] \gets CAM[n,h,w,p] + 1$
  \EndFor
  \State \Return $CAM$
\EndProcedure

\Procedure{Scoring}{$CAM_s', M, \theta$}
  \State \textbf{given} $k_s\in\N$, \textsc{ScoreTable}$(\cdot)$
  \State \textbf{input:} $CAM_s'\in\Nzero^{N\times (H-2)\times (W-2)\times k_s}$, $M\in\Nzero^{N\times H\times W}$, $\theta\in\N$
  \State \textbf{output:} $S\in\N$

  \State Initialize $B\in\{0,1\}^{N\times H\times W}\gets 0$,
  $pattern\in\{0,1\}^{l^2}\gets 0$,
  $match\_line\in\{0,1\}^{k_s}\gets 0$,
  $S\gets 0$
  \State $B \gets \textsc{Binarize}(M,\theta)$

  \For{$n, h, w \gets 0$ to $N-1, H-l, W-l$}
    \State $pattern \gets \textsc{Flatten}\big(B[n,\,h:h+l-1,\,w:w+l-1]\big)$
    \State $match\_line \gets \textsc{CAMSearch}(CAM_s'[n,h,w,:],\, pattern)$
    \State $S \gets S + \textsc{ScoreTable}(match\_line)$
  \EndFor
  \State \Return $S$
\EndProcedure
\end{algorithmic}
\normalsize
\end{algorithm}

\subsubsection{Training Phase}
\begin{figure}[h]
    \centering
    \includegraphics[width=\columnwidth]{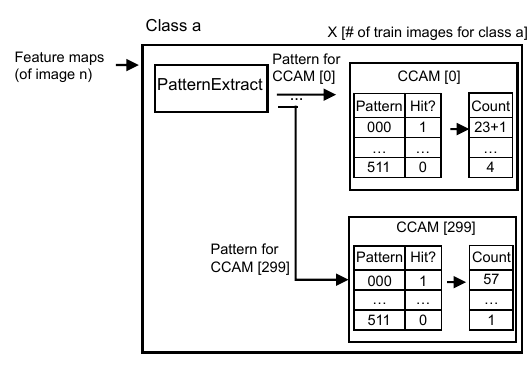}
    \caption{The CCAMCountSpatial process for memory-embedded plasticity.}
    \label{fig:ccam_spatial}
\end{figure}

Training is performed independently for each target class. If hardware resources are available, this operation can be parallelized to train all classes at the same time. A dedicated CCAM instance is assigned to each spatial coordinate $(h, w)$ as shown in \textbf{Fig.~\ref{fig:scoring_concept_feat}}.   As shown in \textbf{Fig.~\ref{fig:ccam_spatial}}, each counter in the CCAM increments upon a pattern hit, achieving memory hardening or plasticity. In particular, the figure shows the frequency count for the second stage 12 edge filtered feature maps of size 7$\times$7. This entails 5$\times$5 CCAMs to stride 3$\times$3 patterns. Thus, a total of 300 CCAMs are required at the scoring stage to assign scores to patterns for each of the strided locations.

\subsubsection{Inference Phase}
\begin{figure}[h]
    \centering
    \includegraphics[width=\columnwidth]{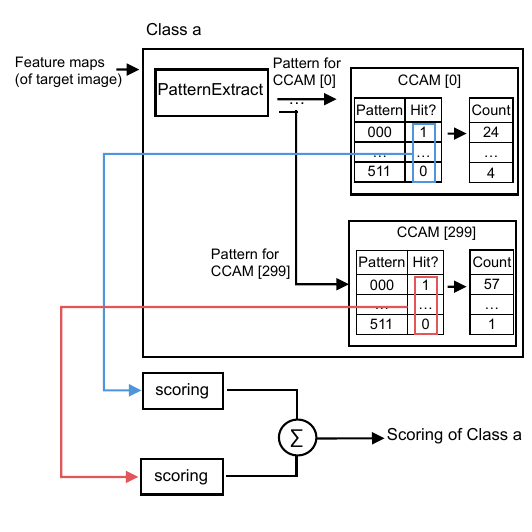}
    \caption{Parallel matching and scoring process during the inference phase.}
    \label{fig:scoring_inference}
\end{figure}

During inference, queries are compared against top-ranked stored filter patterns and scoring patterns in parallel. \textbf{Fig.~\ref{fig:scoring_inference}} illustrates the final scoring stage of a class. The scores for the hit locations are all summed for all feature maps locations for an image to derive a representative score for the class. The CAM architecture ensures $O(1)$ search complexity, providing the high-speed processing required for real-time edge computing.

\section{Hardware Architecture Design (FPGA Implementation)}

This section details the hardware implementation of the proposed FLASCHE accelerator. To demonstrate feasibility in edge environments, the design focuses on maximizing parallel processing throughput while minimizing hardware resource consumption. A critical challenge in implementing CAM-based neural networks on FPGAs is the ``logic explosion'' caused by synthesizing CAMs purely with LUTs. To address this, we propose a BRAM-based distributed CAM emulation architecture. The architecture is organized as a modular pipeline consisting of preprocessing, feature extraction, and scoring blocks, all designed to support on-chip learning and real-time inference.

\subsection{Integrated FLASCHE On-Chip Learning Pipeline}

The complete FLASCHE learning framework integrates normalization, hierarchical feature extraction, CAM-based learning, and scoring into a unified on-chip pipeline. All computations rely on binary comparisons and low-cost accumulations, requiring no floating-point arithmetic or backpropagation. This makes FLASCHE ideally suited for FPGA implementations where resource efficiency, low latency, and parallel processing are efficiently processed.

\subsection{Effect of Curve Filtering on Down-scaled MNIST Dataset}
\begin{figure}[H]
    \centering
    \includegraphics[width=0.92\linewidth]{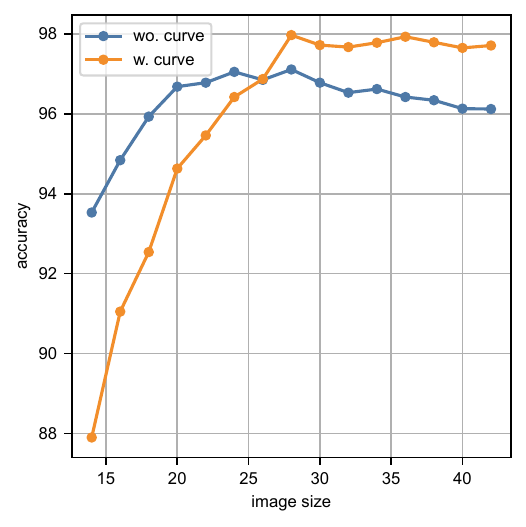}
    \caption{Accuracy comparison on downscaled MNIST dataset with and without the curve-filter stage.}
    \label{fig:digits_curve_latex}
\end{figure}

\textbf{Fig.~\ref{fig:digits_curve_latex}} compares the MNIST classification accuracy as the input resolution is progressively increased from 14×14 to 42×42 in steps of 2, under two settings: without the curve-filter stage, with one application. At the original resolution (28×28), adding curve filtering yields a modest improvement from 97.11\% to 97.97\%, suggesting that the second-stage 3×3 filters can effectively capture curved strokes and higher-order digit structures when sufficient spatial detail is available. As the image size increases through upscaling, the accuracy gap between using and not using the curve filtering becomes larger. 

However, as the input is downscaled, the benefit of curve filtering rapidly diminishes. At 24 × 24, the curve stage already under performs the edge-only baseline (96.42\% vs. 97.05\%), and this gap widens at 20×20 (94.63\% vs. 96.68\%) and 16×16 (91.05\% vs. 94.84\%). When resolution decreases, digit strokes are represented by only a few pixels, and the down sampling process distorts corners and junctions. In this regime, the first-stage edge filters already extract most of the useful structure, while the additional curve-filter stage amplifies quantization noise and shape distortion instead of providing additional discriminative patterns.

For this reason, we do not employ the curve-filter stage for the Digits dataset, whose 8×8 images suffer from even more severe loss of fine-grained contour information. On such low-resolution inputs, a single edge-filtering stage followed by CAM-based scoring offers a better accuracy–complexity trade-off than applying the multi-stage filtering. Refer to \hyperref[sec:S3]{S3} for a more comprehensive evaluation of accuracy across different image resolutions regarding the inclusion of the curve filter.

\begin{figure*}[t]
    \centering
    \includegraphics[width=\textwidth]{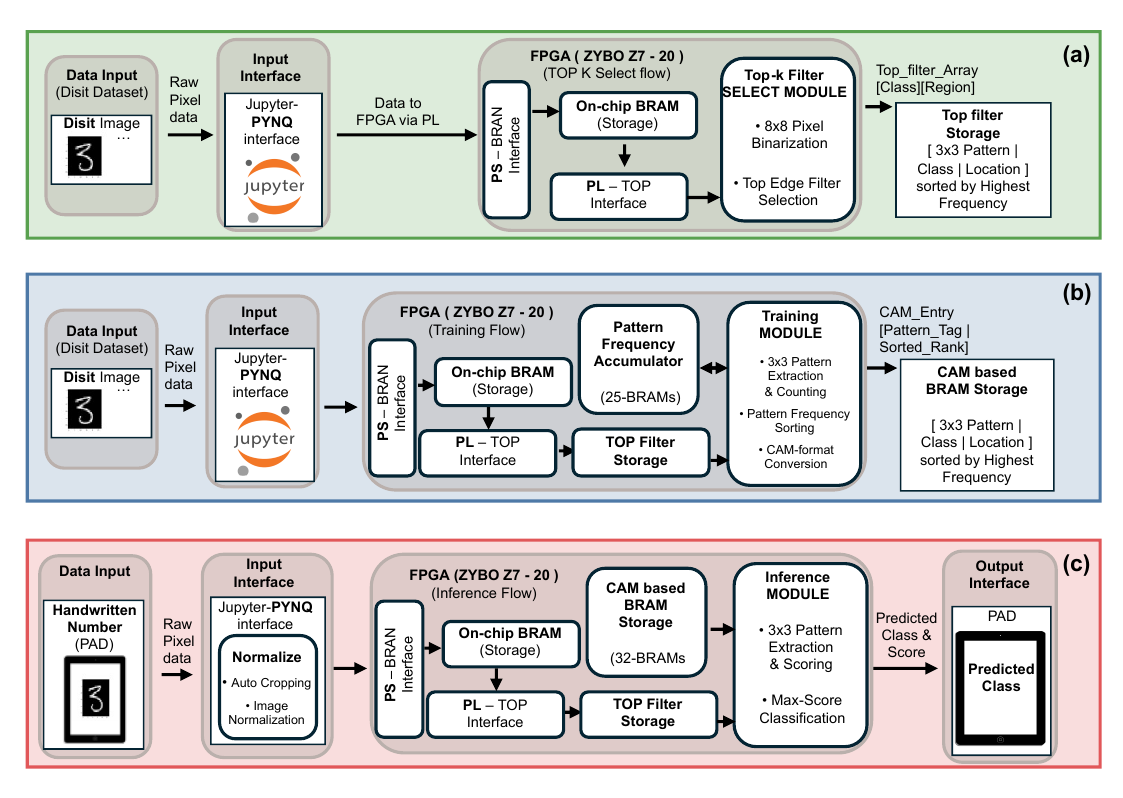}
    \caption{\textbf{Overall flow of the proposed FLASCHE architecture.} The pipeline consists of three main operational phases: (a) Top-filter selection flow, (b) Training flow, and (c) Inference flow.}
    \label{fig:overall_flow}
\end{figure*}
\subsection{FPGA System Architecture Overview}

\textbf{Fig.~\ref{fig:overall_flow}} illustrates the overall system architecture of the proposed FLASCHE hardware accelerator. The design adopts a pipelined structure to minimize external memory access and improve throughput. The system is primarily composed of a data management unit, a computation pipeline, and a control unit. For a detailed overall diagram and description of the Hardware Description Language (HDL) design for FPGA is provided in Supplementary \hyperref[sec:S1]{S1} and \hyperref[sec:S2]{S2}.

Initially, input images are loaded into the input buffer and processed in a streaming manner through CPU interface. The feature extraction module of the FPGA then performs edge filtering and max pooling to generate local features, which are subsequently converted into binary pattern addresses by the encoder. The core computation unit, the CCAM Array, queries these addresses in parallel to perform pattern matching. The matching results are forwarded to the scoring unit, where they are accumulated into final class scores.

All modules are synchronized by a centralized finite state machine (FSM), ensuring a systolic-like operation where data flows continuously every clock cycle. This architecture efficiently utilizes the BRAM and LUT resources of the FPGA while delivering real-time inference performance.

\subsection{PS-PL Processing Architecture}
In this study, a Zynq SoC-based Python Productivity for Zynq (PYNQ) framework is utilized for the efficient control and real-time verification of the hardware accelerator. The entire system is designed with a strict functional partition between the software-driven processing system (PS) (CPU based) and the hardware-driven programmable logic (PL) (FPGA based). Operating within a Python runtime environment, the PS manages the overall system control flow, hosts a web interface for tablet, and performs real-time image preprocessing on user touch inputs (e.g., auto-cropping and B\'{e}zier curve-based jitter compensation). Detailed image preprocessing methods are described in Supplementary \hyperref[sec:S4]{S4}. The hardware-driven PL alleviates computational bottlenecks by executing the core deep learning and inference, which includes BRAM-based CCAM emulation and MAC-free parallel operations. The preprocessed $8 \times 8$ pixel data from the PS is streamed at high speed to the PL via an Advanced eXtensible Interface (AXI) direct memory access (DMA) channel. Subsequently, the inference results and status register values are retrieved by the PS through an AXI General-Purpose Input/Output (GPIO) channel, establishing a cohesive architecture that delivers instantaneous feedback to the user.

\subsection{BRAM-Based CAM Emulation Architecture}

\begin{figure*}[h]
    \centering
    \includegraphics[width=\linewidth]{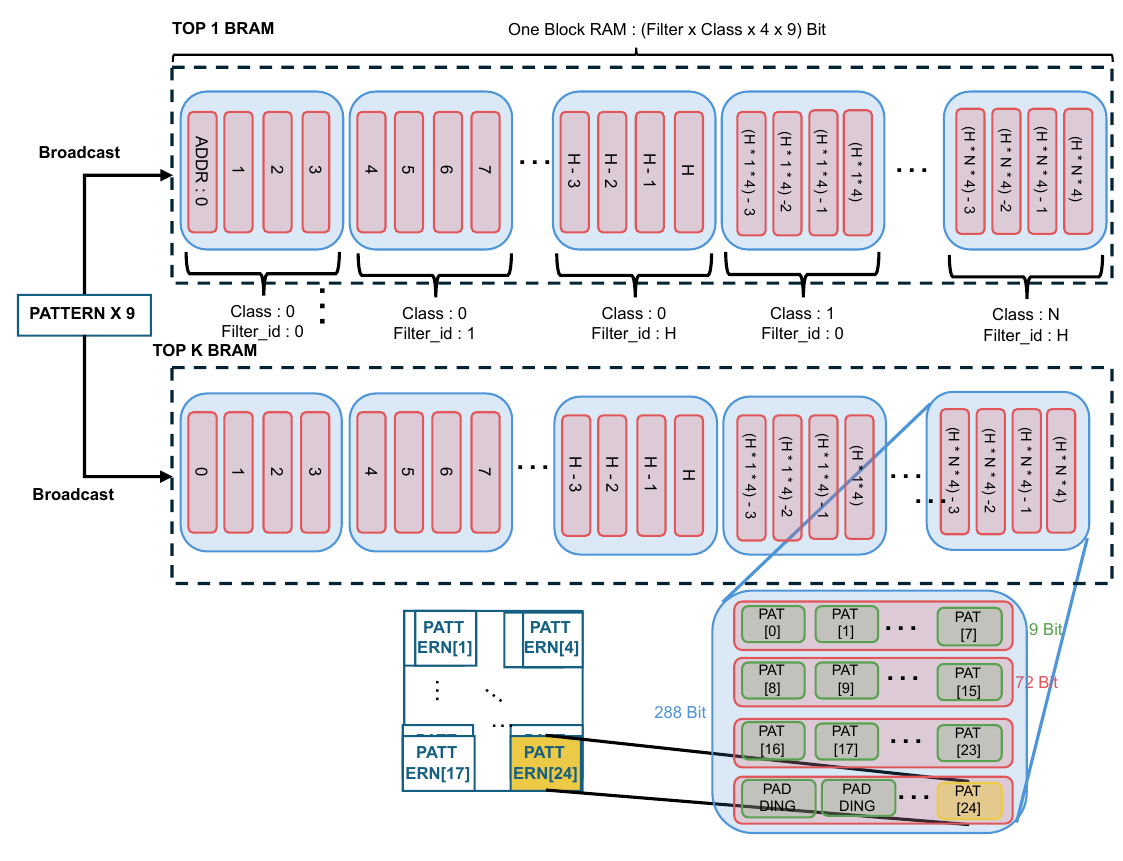}
    \caption{CAM emulation using BRAM.}
    \label{fig:cam_to_bram}
\end{figure*}

This work implements 3,000 instances of a \textit{32-entry $\times$ 9-bit} CAM module on an FPGA-based AI accelerator as shown in \textbf{Fig.~\ref{fig:cam_to_bram}}. A direct implementation using LUTs and flip-flops (FF) would require 
$64 \times 9 = 576$ bit-level comparators and the same number of FFs for a single CAM module. 
Scaling this to 3,000 modules results in:

\[
576 \times 3000 = 1,728,000 \text{ comparators and FFs},
\]

which far exceeds the logic resources available on devices such as the Zybo Z7-20.  
Thus, an LUT/FF-only CAM realization is physically infeasible.

To overcome this limitation, we design an entry-distributed BRAM-based CAM emulation architecture.  
Instead of storing each CAM module independently, the proposed design \textit{transposes} CAM data across 32 parallel BRAMs as shown in \textbf{Fig.~\ref{fig:cam_to_bram}}:

\begin{itemize}
    \item BRAM\_1 stores Entry[0](RANK 0) from all 3,000 CAM modules,
    \item BRAM\_2 stores Entry[1](RANK 1) from all modules,
    \item $\dots$
    \item BRAM\_32 stores Entry[31](RANK 31) from all modules, where K=32 for the figure.
\end{itemize}

When the same address $i$ is applied to all BRAMs,  
BRAM\_1 outputs CAM[i]'s Entry[0], BRAM\_2 outputs Entry[1], and BRAM\_32 outputs Entry[31].  
Thus, all 31 entries of CAM[i] are examined \textbf{in a single cycle}, emulating fully parallel CAM search without LUT-based comparators.

To maximize the Zybo Z7-20's BRAM efficiency, we utilize the 72-bit native BRAM width.  
Each BRAM word packs eight 9-bit CAM entries:

\[
P = \frac{W}{M} = \frac{72}{9} = 8.
\]

As a result, the architecture processes eight CAM modules in parallel per cycle.  
Given 3,000 CAM modules, the total cycles required for complete search become:

\[
\frac{3000}{8} = 375 \text{ cycles}.
\]

This sequential–parallel trade-off arises from BRAM capacity constraints.  
On larger FPGAs, more CAM entries can be packed per BRAM word, resulting in proportionally higher throughput.  
Therefore, the proposed BRAM-distributed structure is scalable as the device resources increase.

\section{Experimental Results}

\subsection{Experiment Setup}
The proposed FLASCHE architecture was evaluated using both software-based simulation and hardware-based implementation. For software validation, the MNIST dataset (60,000 training and 10,000 test images, $28 \times 28$ resolution) was used to verify the learning behavior, pattern ranking, and scoring logic. All software experiments were performed using Python with bit-level simulation of the pattern encoder and CCAM-based scoring pipeline.

For hardware validation, the Digit dataset (1500 training and 297 test images, $8 \times 8$ grayscale images) was used. The system was implemented on the Zybo Z7-20 FPGA platform. The entire FLASCHE pipeline---including edge filtering, max pooling, patch encoding, CCAM search, and score accumulation---was synthesized in the PL fabric using Vivado 2023.2. The PS (ARM Cortex-A9) handled the configuration of the experiment, initialization of the learning-group, and collection of the final inference results.

The FPGA operates at a maximum frequency determined by timing closure, and all reported resource usage corresponds to post-implementation results.


\subsection{Accuracy Results}
The proposed method achieves high recognition accuracy on both datasets despite the absence of multipliers, backpropagation, or floating-point computation.

\begin{itemize}
    \item \textbf{MNIST (Software):} The FLASCHE algorithm achieves an accuracy of \textbf{97.97\%} using a dual-stage $2 \times 2$ filter selection/convolution and $3 \times 3$ filter selection/convolution followed by CCAM-based scoring.The normalization and thresholding pipeline effectively preserves discriminative features without convolutional weight multiplications.
    
    \item \textbf{Digits (FPGA):} The hardware-implemented pipeline achieves \textbf{99.33\%} classification accuracy on the Digits dataset, which corresponds exactly to simulation results. The simplified single-stage filtering pipeline is particularly suited for low-resolution inputs, maintaining high accuracy while reducing hardware cost.
\end{itemize}

These results demonstrate that FLASCHE can achieve competitive performance without gradient-based learning, making it highly suitable for low-power embedded systems.


\subsection{Hardware Resource Usage and Power Analysis}

\textbf{Table~\ref{tab:resource_usage}} summarizes the hardware resource usage of the complete FLASCHE implementation on the Zybo Z7-20 FPGA. The design avoids Digital Signal Processor (DSP)p usage and reduces LUT consumption by mapping CAM operations onto BRAM-based entry-distributed structures.

\begin{figure}[h]
    \centering
    \includegraphics[width=\linewidth]{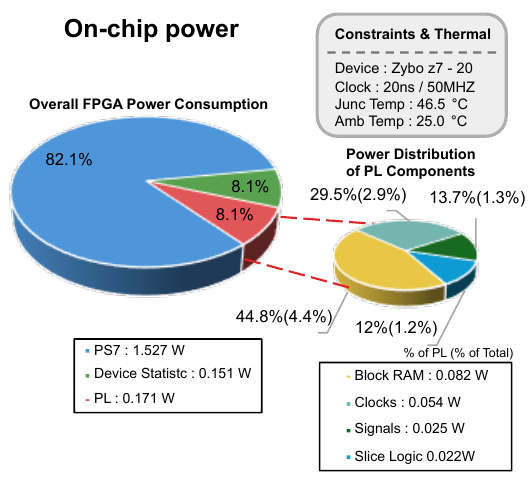}
    \caption{Power consumption breakdown and environmental constraints within a single column.}
    \label{fig:power}
\end{figure}

In terms of power consumption, the post-implementation power analysis estimates the total on-chip power to be 1.862\,W. As seen in \textbf{Fig.~\ref{fig:power}}, the PS and PL consume different amounts of power; the ARM-based PS accounts for 1.527\,W of the total. In contrast, the FLASCHE accelerator logic (TopModule\_0) within the PL consumes 0.171\,W.

Within the PL, Block RAMs account for 0.082\,W. This BRAM power consumption is a structural overhead arising from \textit{emulating} CAM functionality using standard FPGA memory fabrics. The current architecture requires simultaneous activation of multiple BRAM blocks to mimic parallel search operations. In a future migration to an Application-Specific Integrated Circuit (ASIC) utilizing custom CAM macros or native CAM circuits, this emulation overhead would be eliminated. Consequently, replacing the BRAM-based emulation with actual CAM hardware is expected to reduce dynamic power consumption, increase throughput, and reduce the dependency on general-purpose memory resources compared to the current FPGA prototype.

The operating frequency after place-and-route is 50\,MHz. Compared with conventional FPGA-based CNN accelerators, FLASCHE requires fewer LUTs, utilizes zero DSP blocks, and operates at a PL power of 171\,mW, demonstrating its applicability for power-constrained edge devices.

\begin{table}[htbp] 
    \centering
    \caption{Hardware resource usage on Zynq Z7-20 FPGA.}
    \label{tab:resource_usage}
    \begin{tabular}{l c c c}
        \toprule
        \textbf{Resource} & \textbf{Used} & \textbf{Available} & \textbf{Utilization} \\
        \midrule
        LUT            & 46,796 & 53,200  & 87.96\% \\
        FF             & 36,896 & 106,400 & 34.68\% \\
        DSP48          & 0      & 220     & 0\%     \\
        BRAM (36K)     & 100    & 140     & 71.43\% \\
        \bottomrule
    \end{tabular}
\end{table}

\subsection{Performance Analysis: Latency and Throughput}

The performance of the FLASCHE accelerator is analyzed across three distinct phases: Top-Filter Selection, Training, and Inference. All measurements are based on a system clock frequency of 50\,MHz (20\,ns period).

\subsubsection*{1) Training}
In the training phase, the system extracts patterns and updates the hit counts in the CCAMs. Unlike inference, this process involves a Read-Modify-Write (RMW) operation for the BRAM-based counters. Let $C_{\text{train}}$ denote the cycles required to update all CAM modules for a single training image. Due to the BRAM-based emulation architecture, which processes 8 modules in parallel, the base cycle count is determined by the total number of modules ($M=3000$) and the packing factor ($P=8$).
\[
C_{\text{train}} \approx \alpha \times \frac{M}{P} = \alpha \times 375 \;\text{cycles},
\]
where $\alpha \ge 1$ represents the overhead for counter updates. This ensures that the system can process training samples at high speed, enabling rapid on-chip adaptation.

\subsubsection*{2) Training Latency and Scalability}

Let $C_{\text{total}}$ denote the total cycles required for the dataset and $C_{\text{train}}$ be the average cycles per image. Then,

\[
\text{Total Time} = \frac{C_{\text{total}}}{50\,\mathrm{MHz}}, 
\qquad
\text{Per-Image Latency} = \frac{C_{\text{train}}}{50\,\mathrm{MHz}}.
\]

Based on the simulation results processing 83.5\% of the Digits dataset (1,500 images) for training, the estimated performance is:

\begin{itemize}
    \item \textbf{Total Training Cycles ($C_{\text{total}}$):} 345,157 cycles (Total 6.90\,ms elapsed)
    \item \textbf{Cycles per Image ($C_{\text{train}}$):} $\approx$ 240 cycles (Demonstrating rapid on-chip adaptation)
    \item \textbf{Scalability:} While post-training sorting is currently sequential, the architecture allows for significant acceleration by connecting multiple FPGAs in parallel or employing parallel sorting networks on higher-end devices to handle multiple classes simultaneously.
\end{itemize}

\subsubsection*{3) Inference Latency and Throughput}
Inference latency is defined as the number of clock cycles required to process a single input image, which comprises filtering, encoding, and score accumulation. Since the CAM search is read-only and fully pipelined, the latency is dominated by the sequential scanning of the 375 BRAM addresses (derived from $3000/8$).
Let $C_{\text{infer}}$ be the total cycles per image. Then,

\[
\text{Latency} = \frac{C_{\text{infer}}}{50\,\mathrm{MHz}},
\qquad
\text{Throughput} = \frac{50\,\mathrm{MHz}}{C_{\text{infer}}}\;\mathrm{images/s}.
\]

With the pipelined FLASCHE architecture, the estimated performance is:

\begin{itemize}
    \item \textbf{Cycles per image ($C_{\text{infer}}$):} $\approx$ 375 cycles (plus pipeline depth overhead)
    \item \textbf{Inference Throughput:} $\approx$ 133,333 images/s (theoretical max at 375 cycles)
    \item \textbf{Energy Efficiency:} High due to the DSP and multiplier free pipeline.
\end{itemize}

Because all operations are PIM-based and rely exclusively on deterministic parallel BRAM lookups, the latency per image remains significantly lower and more predictable than MAC based CNN accelerators.

\section{Discussion}

A distinct advantage of the proposed approach lies in the deterministic nature of its computation. Unlike conventional deep learning accelerators that often suffer from precision loss due to floating-point approximations or quantization errors, FLASCHE relies exclusively on binary comparisons, integer counting, and exact pattern matching. Since the algorithm involves no approximate multiplications, derivatives, or integral calculus, the hardware execution is mathematically identical to the software model. This ensures that the FPGA on-chip performance is a bit-exact replica of the simulation results, guaranteeing reliable deployment without the discrepancy often found in analog-mixed-signal or reduced-precision implementations. These properties also make the proposed pipeline particularly attractive for efficient hardware realization.

In line with these advantages, the proposed FLASCHE architecture demonstrates that a lightweight, fully feedforward learning and inference pipeline can be efficiently mapped onto FPGA hardware. Employing an entry-distributed BRAM-based CAM emulation scheme, our implementation successfully avoids the logic explosion inherent in LUT/FF-based CAM constructions. It achieves a practical inference latency of approximately 481 cycles on the Zynq-7000 FPGA for the Digits dataset. However, this result should be interpreted in the context of the target device used in this study.

It is important to note that the performance reported in this work reflects the resource and frequency limitations of a mid-range FPGA device. On higher-end platforms---such as Xilinx Ultrascale, Virtex, or Intel Stratix families---the available BRAM bandwidth, memory width, and clock frequency increase substantially. Because FLASCHE naturally scales with BRAM parallelism, the number of CAM modules processed per cycle would increase proportionally, leading to a significant reduction in total search cycles and an immediate improvement in throughput.

Furthermore, our CAM functionality is implemented through BRAM-based emulation. If future versions were to incorporate true resistive or magnetic CAM primitives---such as Magnetoresistive Random Access Memory (MRAM)-CAM \cite{Wu_2025}, Resistive Random Access Memory (ReRAM)-CAM \cite{Pan_2024}, Ferroelectric Field-Effect Transistor (FeFET) \cite{Reis_2019}, or Magnetoelectric Field-Effect Transistor (MEFET)-based \cite{Sanjeet_2024} associative memory---the system could benefit from: (i) ultra-fast parallel matching, (ii) substantially lower energy per query, (iii) higher density, and (iv) fully parallel search capability without sequential BRAM accesses. Such memory-centric primitives would further enhance the suitability of FLASCHE for ultra-low-power edge intelligence applications.

Overall, although the current FPGA implementation already provides practical inference speed and on-chip learning capability, the architecture possesses clear scalability toward larger FPGA devices and even greater potential when mapped onto next-generation non-volatile CAM hardware. 


\section{Summary and Conclusions}

This paper introduced FLASCHE, a memory-centric on-chip learning framework that extends the original SLDP with CNN-inspired feature extraction while preserving a fully feedforward computational structure. The proposed pipeline incorporates pixel normalization, two-stage filtering, pattern-based scoring, and CAM-driven associative learning---without requiring any gradient calculation, backpropagation, or floating-point multiplications.

Experimental results demonstrate that FLASCHE achieves high classification accuracy with low computational complexity due to the utilization of CAM for core processing. In software simulation, the system achieved 97.97\% accuracy on MNIST, and in FPGA implementation, the design achieved 99.33\% accuracy in the Digits dataset. The absence of complex calculus and approximate arithmetic ensures that the on-chip accuracy matches the simulation results exactly, validating the robustness of the hardware-friendly algorithm.

From a hardware perspective, we proposed an entry-distributed BRAM-based CAM emulation that enables large-scale associative search on FPGA without LUT-intensive bit comparators. Using the 72-bit BRAM width, eight 9-bit CAM entries are packed into a single word, allowing eight CAM modules to be processed per cycle. With this architecture, a total of 3,000 CAM modules can be searched in approximately 375 clock cycles, demonstrating the scalability and efficiency of the design. As a demonstration, we include a supplementary video showing both training and inference based on the Digit dataset (Supplementary \hyperref[sec:S4]{S4} and Supplementary \hyperref[sec:VideoS1]{Video 1}).

In conclusion, FLASCHE represents a compact, hardware-friendly, and highly scalable learning--inference framework suitable for real-time edge intelligence. Its combination of low computational overhead, FPGA-friendly architecture, and compatibility with emerging PIM memory technologies positions FLASCHE as a promising foundation for future ultra-low-power neuromorphic accelerators.

\section*{Data Availability}
The datasets analyzed during the current study (MNIST and Digits) are publicly available. The software simulation code and FPGA hardware implementation details for the proposed FLASCHE framework are openly available in GitHub at \url{https://github.com/dongwhi-ai/FLASCHE}.

\section*{Acknowledgements}
This work was supported in part by the National Research Foundation of Korea (NRF) grant funded by the Korea government (MSIT) (No. RS-2023-00207816), in part by the National R\&D Program through the National Research Foundation of Korea (NRF) funded by the Ministry of Science and ICT (No. RS-2020-NR047143), and in part by the Basic Science Research Program through the National Research Foundation of Korea (NRF) funded by the Ministry of Education (No. 2022R1F1A1074948). This research is (partially) funded by the BK21 FOUR program of National Research Foundation of Korea.(GS-5-JO-NON-20250637) The EDA tool was supported by the IC Design Education Center (IDEC), Korea.

\end{document}